\documentclass{article}

\usepackage[margin=1in]{geometry}
\usepackage{bm}
\usepackage{amsmath,amssymb}
\usepackage{amsthm}
\usepackage{graphicx}
\usepackage{subcaption}
\usepackage{url,bm}
\usepackage{enumerate}
\usepackage{multirow}
\usepackage{color}
\usepackage[colorlinks=true,linkcolor=blue]{hyperref}
\usepackage{algorithm,algorithmicx,algpseudocode}
\usepackage{amssymb, amsmath, amsthm,mathtools}
\usepackage{cite}
\usepackage{authblk}
\usepackage{booktabs}

\newtheorem{theorem}{Theorem}[section]
\newtheorem{proposition}[theorem]{Proposition}
\newtheorem{corollary}[theorem]{Corollary}
\newtheorem{lemma}[theorem]{Lemma}
\newtheorem{definition}{Definition}
\newtheorem{assumption}{Assumption}

\theoremstyle{remark}
\newtheorem{remark}{Remark}[section]
\newtheorem{example}{Example}
\theoremstyle{plain}

\DeclareMathOperator{\KL}{KL}
\DeclareMathOperator{\Cov}{Cov}

\newcommand{\R}{\mathbb{R}}
\newcommand{\E}{\mathbb{E}}
\newcommand{\calP}{{\cal P}}
\newcommand{\calN}{\mathcal{N}}
\newcommand{\calL}{{\cal L}}
\newcommand{\calJ}{{\cal J}}
\newcommand{\W}[0]{\mathcal{W}_2}
\newcommand{\eps}{\varepsilon}
\newcommand{\Dstar}{\mathbb D^*}
\newcommand{\SW}{\mathrm{SW}_2}

\usepackage[dvipsnames]{xcolor}

\graphicspath{{figures/}}

\title{Sinkhorn Distributionally Robust Optimization \\
via Schr\"odinger bridge matching}

\author[1]{Xiuyuan Cheng}
\author[2]{Yao Xie}

\affil[1]{{\small Department of Mathematics, Duke University}}
\affil[2]{\small H. Milton Stewart School of Industrial and Systems Engineering, Georgia Institute of Technology}

\date{\vspace{-10pt}}

\begin{document}

\maketitle

\begin{abstract}
Entropy-regularized Wasserstein distributionally robust optimization (DRO), also known as Sinkhorn DRO, minimizes the worst-case expected loss over distributions in a transport neighborhood of a reference law. We propose to use Schr\"odinger bridge matching to learn the drift of a diffusion that generates samples from the least favorable distribution (LFD). For a fixed loss and quadratic transport cost, the LFD is the terminal marginal of a Schr\"odinger bridge. Because the terminal marginal is free, the optimal coupling has an explicit conditional endpoint density, and its Brownian-bridge lift is already Markov. As a result, a single population regression on bridge states sampled from this lift recovers the optimal drift, the optimal coupling, and the worst-case marginal. This regression is simulation-free and requires no transport plan, Sinkhorn iterations, or iterative Markovian fitting. An exact time-temperature rescaling represents the optimal drifts for all reward and entropy parameters by a single drift field. We learn this field with one neural network and use the resulting diffusion to generate worst-case samples at new parameter pairs without retraining. To train the network, we pool source-endpoint pairs from all temperatures of a replica-exchange MCMC teacher. When the teacher has not reached equilibrium, we propose an iterative scheme in which the learned diffusion generates endpoints to initialize the next round of conditional MCMC. Under suitable conditions, the population iterates converge to the optimal coupling at an explicit geometric rate in Kullback-Leibler (KL) divergence. We also bound the KL error in the generated coupling and terminal marginal in terms of the student's matching error and the teacher's deviation from equilibrium. We illustrate the single-round method on two- and sixteen-dimensional examples and in the latent space of an image autoencoder.

\end{abstract}

\section{Introduction}

Distributionally robust optimization (DRO) addresses decision-making under distributional uncertainty by minimizing the worst-case expected loss over a prescribed family of distributions \cite{delage2010distributionally}. In Wasserstein DRO, this family consists of distributions within a given transport distance of a reference distribution \cite{mohajerinesfahani2018data,blanchet2019quantifying,gao2023distributionally}. For a fixed decision model, a distribution attaining the inner maximum is called a least favorable distribution (LFD). Generating samples from the LFD allows us to examine how the model behaves under an adverse distribution shift. For instance, given an image classifier, we can inspect which changes to an input image increase its classification loss.

In entropy-regularized Wasserstein-2 DRO (Sinkhorn DRO) with quadratic transport cost,
the optimal coupling admits an explicit representation in terms of Gaussian integrals \cite{wang2025sinkhorn}.
Specifically, the conditional law of the endpoint $Y$ given $A=a$ is obtained by tilting $\mathcal{N}(a,\eps I)$ toward higher loss.
Recent work has developed gradient-flow samplers for worst-case distributions \cite{xu2026gradient} and iterative methods for sampling these conditional Gibbs laws \cite{wang2025iterative}.
However, the samplers represent the LFD by a finite set of samples, and each new source point requires a fresh run of the conditional sampler.
This motivates learning a generator that represents the continuous LFD and can be applied to new source points.

To this end, FlowDRO introduced a flow-based generator that learns a transport map from the reference distribution to the LFD in Wasserstein DRO \cite{xu2024flow}.
A neural generator has also been used for Sinkhorn-robust hypothesis testing, where the optimal transport map is computed as the input gradient of an input-convex neural network \cite{zhang2026hypothesis}.
In this work, we show that the dynamic Schr\"odinger bridge (SB) formulation of entropic OT
naturally recasts the entropic Wasserstein DRO problem as learning the drift of a diffusion process, namely a stochastic differential equation (SDE) with a drift velocity field and a Brownian motion term. 
Thanks to that the terminal marginal is free in this DRO problem, we can dispense with the iterative Markovian fitting in Schr\"odinger bridge matching.
In particular, when source--endpoint pairs $(A,Y)$ from the optimal coupling are available,
we can learn the drift directly by Brownian-bridge matching 
 {\it without} simulating SDE trajectories during training.
Below, we start from the optimal coupling of the entropic DRO problem
and then introduce its dynamic formulation and the drift-learning problem.

\paragraph{The entropic DRO problem,} also known as Sinkhorn DRO. 
Let $P \in \calP_2(\R^d)$ be the reference distribution, possibly empirical, and let $\ell: \R^d \to \R$ be a fixed loss. We write $A\sim P$ for the random source and $Y$ for the random endpoint, with respective values $a$ and $y$. For the quadratic transport cost $c(a,y) = \frac12\|y-a\|^2$ and $\eps > 0$, define the entropic transport cost
\begin{equation}\label{eq:cost}
C_\eps(P,Q) = \inf_{\substack{\pi \in \Pi(P,Q) \\ \pi(da,dy) = P(da) r_a(y) dy}}
\int \Big[ \frac12 \|y-a\|^2 + \eps \log r_a(y) \Big] \pi(da,dy),
\end{equation}
where $\Pi(P,Q)$ is the set of couplings and $r_a$ is the conditional density of $Y$ given $A=a$. The entropy is taken relative to the fixed reference $P \otimes {\rm Leb}$, which allows $P$ to be empirical. For a reward parameter $\gamma > 0$, we consider the penalized inner problem of DRO,
\begin{equation}\label{eq:dro}
\max_{Q} \Big\{ \E_{Y \sim Q}\, \ell(Y) - \frac{1}{\gamma} C_\eps(P,Q) \Big\},
\end{equation}
where $1/\gamma$ is the penalty coefficient associated with the transport-cost constraint. Multiplying the objective in \eqref{eq:dro} by $\gamma$ and writing $F = \gamma \ell$, we can equivalently minimize over couplings $\pi$ with $\pi_0 = P$ the objective
\begin{equation}\label{eq:JF}
\calJ_F(\pi) = \int \Big[ \frac12 \|y-a\|^2 + \eps \log r_a(y) - F(y) \Big] \pi(da,dy).
\end{equation}
We denote the minimizer by $\pi^*$ and the LFD by $Q^* = \pi^*_1$, its second marginal.

\paragraph{Dynamic formulation and the learning of a drift}
The dynamic formulation of entropic OT lifts a coupling to a law on paths by joining each source--endpoint pair with a Brownian bridge \cite{leonard2014survey}.
The resulting optimization over path laws also has a stochastic control interpretation.
We recap these details in Section~\ref{subsec:gibbs}. 
Specifically, starting from \(X_0\sim P\), we choose a drift \(u\) to maximize the expected terminal reward less the energy of the control, or equivalently to solve
\[
\min_u\ \mathbb E^u\!\left[\frac12\int_0^1 \|u(t,X_t)\|^2\,dt-F(X_1)\right],
\qquad
dX_t=u(t,X_t)\,dt+\sqrt{\varepsilon}\,dW_t,
 \quad t \in [0,1].
\]
The terminal law is free in this problem. Under the optimal drift \(u^*\), the joint law of \((X_0,X_1)\) is precisely the optimal coupling \(\pi^*\), so \(X_1\) has the least favorable distribution \(Q^*\). 
Once $u^*$ is known, simulating this diffusion gives samples from $Q^*$ without computing a transport plan.

In this work, we propose to parametrize the optimal drift with a neural network and learn it by Schr\"odinger bridge matching.
Furthermore, to simultaneously solve the problem for a family of \((\gamma,\varepsilon)\), 
we propose to use a single neural network to parametrize the optimal drift with one additional continuous input variable (instead of two!) after rescaling time. We will show that

\vspace{5pt}
a) \emph{Simulation-free bridge matching.} The optimal path law is the Brownian SB from $P$ to $Q^*$, a Markov diffusion with an explicit drift $u^*$. Because the terminal marginal is free in \eqref{eq:dro}, the optimal coupling can be sampled directly by conditional MCMC on an unnormalized density, and its Brownian-bridge lift is already Markov. Hence a single regression of a bridge label on the bridge state recovers $u^*$, the coupling $\pi^*$ and the marginal $Q^*$ (Section~\ref{subsec:markov}). In contrast to bridge matching between two given marginals, there is no iterative Markovian fitting \cite{shi2023diffusion} and no transport plan to compute \cite{tong2024simulation}: single-round training uses only teacher pairs.
When the teacher coupling differs from \(\pi^*\), we can use the fitted drift to initialize the next round of conditional MCMC.
This yields an iterative version of our procedure, and in Section~\ref{sec:iterative-bm} we prove that the resulting couplings converge to $\pi^*$ under suitable conditions.

\vspace{5pt}
b) \emph{One generator for a family of problems.} After the rescaling $\tau = \gamma(1-t)$, $\nu = \eps/\gamma$, the optimal drifts for all $(\gamma,\eps)$ are given by one field $b(\tau, x; \nu)$ (Proposition \ref{prop:reduction}). The teacher couples the temperatures by replica exchange, where, unlike in the usual use of replica exchange, every replica provides training data, and one student network is trained on the data pooled over the family and used throughout the family. We warm start the teacher chains from smaller to larger $\gamma$ and train the shared student on successive batches while the chains continue to evolve.

\vspace{5pt}
c) \emph{Error guarantees.} We bound the error in the generated source--endpoint coupling, and hence the error in the LFD, in both KL divergence and Wasserstein distance. At the optimal coupling, for an admissible label with uniform time weighting, the excess population matching loss equals the integrated mean squared drift error along the optimal process. Girsanov's theorem relates this error to the KL divergence between the path laws. The Wasserstein bound is derived by driving both processes with the same Brownian motion when the learned drift is Lipschitz. These bounds are first derived for fixed $(\gamma,\eps)$ in Section~\ref{subsec:guarantee}, and the KL bound is extended to a weighted average over parameter values in Corollary~\ref{cor:pooled}.

\vspace{5pt}

Experimentally, we demonstrate the method on 
a 2D example with a reference computed by numerical quadrature, 
a 16-dimensional Gaussian mixture example, and a latent-space image example (Fashion-MNIST). In all examples, one trained network generates worst-case samples across a grid of values of $(\gamma, \eps)$.

In this work, we focus on LFD generation for a fixed loss $\ell$ (a fixed decision model).
We expect that an extension to joint optimization with a decision model is possible by 
adopting the $Q$-optimization step in a single-loop scheme to solve the min-max problem.
The case without entropic regularization has been studied in \cite{cheng2025worst}.
Our theoretical analysis uses population expectations for expositional simplicity, 
without quantifying the finite-sample effect or error of neural network training.
The trained neural drift allows us to generate LFD samples by numerically integrating the learned SDE,
which is ready to be further distilled into one-step generators,
 e.g., by conditional generation models,
 to achieve faster sampling.

\subsection{Related Work}

\paragraph{DRO and Wasserstein DRO.}
Classical examples of DRO include choosing an inventory level from the mean and variance of demand \cite{scarf1958minmax} and constructing a minimax test from a least favorable pair of distributions \cite{huber1973minimax}.
Data-driven formulations use observations to estimate moment bounds \cite{delage2010distributionally} or to construct a Wasserstein ball around the empirical law \cite{mohajerinesfahani2018data}.
For Wasserstein DRO, transport duality characterizes the worst-case expected loss \cite{blanchet2019quantifying,gao2023distributionally} and extends to entropy-regularized costs \cite{azizian2023regularization}.
Generative models offer another way to specify distributional uncertainty.
One approach starts from diffusion models \cite{sohl2015deep,ho2020denoising,song2021scorebased} and defines the ambiguity set by varying the reverse process \cite{wen2025distributionally}.
Another constrains a family of conditional generators by a debiased Sinkhorn divergence \cite{zhang2026generative}.

\paragraph{Sampling and generating worst-case distributions.}
Beyond optimizing the decision variable, recent work on DRO has asked how to sample from the least favorable distribution.
In quadratic Sinkhorn DRO, the optimal conditional law of \(Y\) given \(A=a\) is a loss-tilted Gaussian \cite{wang2025sinkhorn}.
Drawing \(A\sim P\) and then \(Y\) from this conditional law gives a pair \((A,Y)\sim\pi^*\), with \(Y\sim Q^*\).
Iterative sampling methods combine such draws with updates of the decision variable to solve the full Sinkhorn DRO minimax problem \cite{wang2025iterative}.
A static Schr\"odinger half-bridge formulation also yields gradient-flow samplers for the LFD \cite{xu2026gradient}.
We use conditional MCMC to obtain source--endpoint pairs for training, drawing on the use of MCMC to train generators \cite{li2017amortised,xie2018cooperative}.
Section~\ref{subsec:reward-tilted} relates our use of the fitted generator to initialize subsequent chains to work on learned MCMC proposals \cite{albergo2019flow,gabrie2022adaptive}.

A finite sample represents the LFD empirically.
Learning a generator gives a model of the continuous law that can be reused at new source points.
FlowDRO learns a transport map to the LFD in Wasserstein DRO and alternates map and decision updates for the full minimax problem \cite{xu2024flow}.
A single-loop algorithm for minimax optimization in Wasserstein space updates the decision model by gradient descent and the transport map by gradient ascent, training a neural generator to match the transported samples \cite{cheng2025worst}.
For Sinkhorn-robust hypothesis testing, the gradients of learned convex potentials transport the smoothed empirical law under each hypothesis to its least favorable counterpart \cite{zhang2026hypothesis}.
In adversarial distributional training, a classifier is trained against a learned distribution of perturbations for each input \cite{dong2020adversarial}.
In our setting, the dynamic formulation of entropic OT identifies the generator's drift with the optimal stochastic control.
We learn this drift by fitting a neural network to bridge labels from the sampled source--endpoint pairs.

\paragraph{Flow matching and Schr\"odinger bridge matching.}
Flow matching \cite{lipman2023flow,albergo2023building,liu2023flow} learns a velocity field by regressing a conditional velocity on the current state.
Schr\"odinger bridge matching applies the same regression principle to a conditional drift.
Between two prescribed marginals, the bridge can be learned by iterative Markovian fitting \cite{shi2023diffusion}, by regression under an entropic transport plan \cite{tong2024simulation}, or in one matching step with a suitable Schr\"odinger parametrization \cite{gushchin2024light}.
Conditional optimal control extends bridge matching to running state costs \cite{liu2024generalized}.
A distributionally robust bridge formulation allows uncertainty in the source law and penalizes deviations from a prescribed terminal target \cite{sul2026robust}.
In our problem, the source law is fixed and the terminal law is optimized.
Our equilibrium teacher samples the resulting optimal coupling, under which the mixture of Brownian bridges is already Markov \cite{peluchetti2023diffusion}.
One population regression therefore recovers the optimal drift (Section~\ref{subsec:markov}).

\paragraph{Learning diffusion samplers by stochastic optimal control.}
Neural methods for high-dimensional HJB equations approximate value gradients through backward SDEs \cite{han2018solving} or regress both values and gradients by Picard iteration \cite{hanHuLongZhao2026}.
For diffusion sampling, one can estimate a F\"ollmer drift \cite{huang2025schrodinger} or optimize a neural control \cite{zhang2022path}.
Matching methods fit the control from simulated trajectories \cite{domingoenrich2024stochastic} and can use terminal reward gradients as regression labels \cite{domingoenrich2025adjoint}.
Adjoint Sampling uses model-generated endpoints and reference bridges to learn a diffusion for an unnormalized target \cite{havens2025adjoint}, with an extension to general initial laws \cite{liu2025adjointbridge}.
Flow Sampling identifies a different label with the same conditional mean under a Brownian bridge interpolant \cite{havens2026flow}.
In Section~\ref{subsec:labels}, we compare the variances of two labels with this property and use the comparison to motivate their hybrid.
For a fixed source point and zero MALA steps, our exact terminal-gradient update coincides with population Adjoint Sampling.

\section{Dynamic formulation and bridge matching}\label{sec:fixed}

In this section, we fix $(\gamma,\eps)$ and derive the structure that allows the optimal SDE drift to be learned by one regression problem. We first give the explicit optimal coupling and its dynamic representation (Section \ref{subsec:gibbs}), then use the Markov property of the optimal path law to identify its drift as the conditional mean of two bridge labels (Section \ref{subsec:markov}), discuss which label to use (Section \ref{subsec:labels}), and prove that the matching error controls the error of the generated coupling and LFD (Section \ref{subsec:guarantee}). 
Proofs are given in Appendix~\ref{app:proofs-fixed}.

\subsection{Optimal coupling and its dynamic representation}\label{subsec:gibbs}

We introduce a regularity assumption on the loss $\ell $. 

\begin{assumption}[Bounded smooth loss]\label{assump:loss}
$P \in \calP_2(\R^d)$, and $\ell \in C_b^2(\R^d)$, namely $\ell$, $\nabla \ell$ and $\nabla^2 \ell$ are bounded and continuous.
\end{assumption}
For simplicity, we adopt Assumption \ref{assump:loss}
which ensures that all normalizing constants below are finite and  the optimal drift is bounded and Lipschitz in space, uniformly in time. 
This assumption can be relaxed in some cases.
In particular, suppose $\ell\in C^2(\R^d)$, $\sup \ell <\infty$ and
$\|\nabla\ell(y)\|\le C(1+\|y\|)$ for some $C>0$, 
then the following remain valid:
 the conditional Gibbs formula \eqref{eq:coupling}, the optimal drift formula \eqref{eq:drift}, the bridge-label identities \eqref{eq:labels}, and the error bounds in Theorems~\ref{thm:kl} and \ref{thm:w2}.

Let $G_v$ denote the density of $\calN(0, v I_d)$. Define
\begin{equation}\label{eq:h}
g(y) = e^{F(y)/\eps}, \qquad
h_t(x) = \int G_{\eps(1-t)}(y-x) g(y) dy, \quad 0 \le t < 1, \qquad h_1 = g.
\end{equation}
Let $R^P$ be the law on $C([0,1];\R^d)$ of Brownian motion with covariance rate $\eps I_d$ and initial law $P$.
Consider the {\it path problem}
\begin{equation}\label{eq:path}
\min_{\mathbb D:\, \mathbb D_0 = P} \big\{ \eps \KL(\mathbb D \,\|\, R^P) - \E_{\mathbb D} F(X_1) \big\},
\end{equation}
where $ \mathbb D_0$ denotes the law of $X_0$ under $\mathbb D$.
The next proposition  identifies the optimal coupling for the penalized problem \eqref{eq:dro} and the path law that realizes it.
In particular, the expression of the optimal coupling  $\pi^*$ in \eqref{eq:coupling} is  a result of the Gibbs variational principle \cite{dupuis1997weak},
which agrees with the expression obtained in Sinkhorn DRO \cite{wang2025sinkhorn}.
The proposition provides the connection between the optimal coupling $\pi^*$ and the optimal path law $\Dstar$,
which paves the way to the dynamic representation. 

\begin{proposition}[Optimal coupling and path law]\label{prop:gibbs}
Under Assumption \ref{assump:loss}, the unique minimizer of $\calJ_F$ over couplings with first marginal $P$ is
\begin{equation}\label{eq:coupling}
\pi^*(da, dy) = P(da) \frac{G_\eps(y-a) g(y)}{h_0(a)} dy.
\end{equation}
The path problem \eqref{eq:path} has the unique minimizer
\begin{equation}\label{eq:lift}
\frac{d\Dstar}{dR^P} = \frac{g(X_1)}{h_0(X_0)}, \qquad
\Dstar = \int R^P(\cdot \mid X_0 = a, X_1 = y) \, \pi^*(da,dy),
\end{equation}
with value $-\eps\E_P\log h_0(A)=\min_{\pi:\,\pi_0=P}\calJ_F(\pi)+\frac{d\eps}{2}\log(2\pi\eps)$. Its endpoint coupling is $\Dstar_{01}=\pi^*$, its terminal marginal is $Q^*$, and $\Dstar$ is the Brownian SB between $P$ and $Q^*$.
\end{proposition}

Let $\mathbb P^u$ be the law of the controlled SDE
\[
dX_t = u(t,X_t)\,dt + \sqrt{\eps}\,dW_t,\qquad X_0\sim P.
\]
We consider the {\it control problem}
\begin{equation}\label{eq:control}
\min_u \E^u\!\left[\frac12\int_0^1\|u(t,X_t)\|^2\,dt-F(X_1)\right],
\end{equation}
where the minimum is over feedback drifts of finite expected energy.
The control form \eqref{eq:control} describes how the process moves the reference toward high loss at a quadratic cost of control. 
This trade-off determines the terminal law.
We denote by $u^*$ the  {\it optimal drift} in \eqref{eq:control}. 
Classical theory gives the equivalence between the path problem \eqref{eq:path} and the control problem \eqref{eq:control},
and we also have an explicit expression for $u^*$ in terms of the function $h_t$ defined in \eqref{eq:h} 
due to the classical feedback formula \cite{fleming2006controlled}. 

\begin{proposition}[Optimal drift]\label{prop:optimal-drift}
Under Assumption~\ref{assump:loss}, the control problem \eqref{eq:control} has the same value as the path problem \eqref{eq:path},
and $\mathbb P^{u^*}=\Dstar$,
where 
\begin{equation}\label{eq:drift}
u^*(t,x)=\eps\nabla\log h_t(x),\qquad 0\le t\le1.
\end{equation}
This drift also satisfies $\|u^*\|_\infty\le\|\nabla F\|_\infty$ and is Lipschitz in $x$ uniformly in $t$.
\end{proposition}

\paragraph{Sampling the optimal coupling}
Although $Q^*$ is unknown, the terminal factor $g$ is explicit, and the conditional density of $Y$ given $A=a$ under $\pi^*$ satisfies
\begin{equation}\label{eq:teacher}
r^*(y \mid a) \propto \exp\Big\{ \frac{1}{\eps} \Big[ \gamma \ell(y) - \frac12 \|y-a\|^2 \Big] \Big\}.
\end{equation}
The normalizing constant is not needed for MCMC. Drawing $A\sim P$ and running a conditional Markov chain targeting \eqref{eq:teacher} gives pairs $(A,Y)\sim\pi^*$ at equilibrium, without computing a transport plan between $P$ and $Q^*$. We use the Metropolis-adjusted Langevin algorithm (MALA) \cite{roberts1996exponential}: with 
\begin{equation}\label{eq:rya-Uagamma}
r^*(y\mid a) \propto e^{U_{a,\gamma}(y)/\eps},
\quad
U_{a,\gamma}(y) = \gamma\ell(y) - \frac12\|y-a\|^2,
\end{equation}
the proposal from the current state $y$ is
\begin{equation}\label{eq:mala}
Y' = y + \eta \nabla U_{a,\gamma}(y) + \sqrt{2 \eta \eps}\, \xi, \qquad \xi \sim \calN(0, I_d),
\end{equation}
accepted with the Metropolis--Hastings probability (Appendix \ref{app:implementation}). We call the resulting sampler the teacher. This is in contrast to the SB problem between two given marginals, where the coupling is either computed by an entropic OT solver \cite{tong2024simulation} or found by iterating matching and simulation of the learned process \cite{shi2023diffusion}.
In this section, we first study how bridge matching recovers the optimal drift $u^*$ 
when the teacher pairs $(A,Y)$ have the equilibrium law \(\pi^*\). 
In Section~\ref{sec:iterative-bm}, we will introduce an iteration which evolves the coupling 
as each round of conditional MCMC starts from pairs generated by the drift learned in the preceding round.

\subsection{Markov property and recovery of optimal drift}\label{subsec:markov}

\paragraph{Markov property of the optimal path law}

The following theorem  gives the conditional endpoint law under $\Dstar$ by specializing the classical Doob $h$-transform \cite{sarkka2019applied}.

\begin{theorem}[Markov property]\label{thm:recovery}
Under Assumption~\ref{assump:loss}, the optimal path law $\Dstar$ is Markov. For $0<t<1$, its conditional endpoint law is
\begin{equation}\label{eq:future}
\Dstar(X_1\in dy\mid X_t=x,X_0=a)
=\Dstar(X_1\in dy\mid X_t=x)
=\frac{G_{\eps(1-t)}(y-x)g(y)}{h_t(x)}\,dy .
\end{equation}
\end{theorem}

\begin{remark}[Why the Markov property matters]\label{rk:markov}
For a general coupling of $X_0$ and $X_1$, the drift of its Brownian-bridge mixture is $\E[(X_1-X_t)/(1-t)\mid X_0,X_t]$ and may depend on the initial point. Averaging this drift conditional on $X_t$ gives a Markov projection that preserves the one-time marginals but can change the coupling of the two endpoints \cite{shi2023diffusion}. At $\pi^*$, \eqref{eq:future} shows that conditioning also on $X_0$ leaves the endpoint law unchanged. A drift depending only on $(t,X_t)$ can therefore recover the full optimal path law.
\end{remark}

\paragraph{Displacement and terminal-gradient labels}
Draw a source--endpoint pair $(A,Y)\sim\pi^*$ and, independently, $Z\sim\calN(0,I_d)$. 
At time $0<t<1$, we define the Brownian-bridge state $B_t$ 
and the  displacement label $L^{\rm D}_t$ as 
\begin{equation}\label{eq:bridge}
B_t=(1-t)A+tY+\sqrt{\eps t(1-t)}\,Z,\qquad
L^{\rm D}_t=\frac{Y-B_t}{1-t}.
\end{equation}
For any endpoint coupling $\pi$, $\E_\pi$ averages over $(A,Y)\sim\pi$ and the independent Gaussian $Z$ in \eqref{eq:bridge}.
$L^{\rm D}_t$ is the drift toward the sampled endpoint. 
We also define the terminal-gradient label 
\begin{equation}\label{eq:label-LG}
L^{\rm G}_t=\nabla F(Y),
\end{equation}
which  evaluates the reward gradient at that endpoint.
The next proposition  derives both label identities from the conditional endpoint law \eqref{eq:future}. 

\begin{proposition}[Bridge labels for the optimal drift]\label{prop:bridge-labels}
Under Assumption~\ref{assump:loss}, for $0<t<1$ and almost every $x$ under the law of $B_t$,
\begin{equation}\label{eq:labels}
\E_{\pi^*}[L^{\rm D}_t\mid B_t=x]=\E_{\pi^*}[L^{\rm G}_t\mid B_t=x]=u^*(t,x).
\end{equation}
\end{proposition}

The displacement identity also appears in bridge matching \cite{shi2023diffusion}, and the terminal-gradient identity in the drift representation for a tilted Brownian law \cite{lehec2013entropy}. We include an independent proof in the Appendix for completeness.

\paragraph{A family of admissible labels and matching loss}
For a deterministic coefficient $\beta_t\in[0,1]$, define the hybrid label
\begin{equation}\label{eq:Lbeta}
L^\beta_t=(1-\beta_t)L^{\rm G}_t+\beta_t L^{\rm D}_t .
\end{equation}
Every such label has conditional mean $u^*(t,x)$ at the optimal coupling by \eqref{eq:labels}. With a positive time weight $\lambda(t)$, the matching loss under $\pi^*$ is
\begin{equation}\label{eq:matching}
\calL_{\beta,\lambda}(u)=\int_0^1\lambda(t)\,\E_{\pi^*}\|u(t,B_t)-L^\beta_t\|^2\,dt .
\end{equation}
\begin{definition}[Admissible label-weight]
A deterministic coefficient $\beta_t\in[0,1]$ and a positive time weight $\lambda(t)$ form an admissible pair if
\begin{equation}\label{eq:admissible}
\int_0^1\lambda(t)\,dt<\infty,
\qquad
\int_0^1\lambda(t)\frac{\beta_t^2}{1-t}\,dt<\infty.
\end{equation}
\end{definition}

\begin{proposition}[Population bridge matching]\label{prop:population-bridge-matching}
Fix an admissible pair $(\beta,\lambda)$. Let $(A,Y)$ in \eqref{eq:bridge} have any coupling law $\pi$, independently of $Z$. Write $\calL$ for \eqref{eq:matching} evaluated under $\pi$ and suppose the label has finite $\lambda$-weighted second moment. The minimizer among measurable drifts of finite loss is
\begin{equation}\label{eq:population-matching-drift}
v(t,x)=\E_\pi[L^\beta_t\mid B_t=x].
\end{equation}
It is unique up to equality $dt\,\operatorname{Law}_\pi(B_t)(dx)$-almost everywhere, and for every such drift $u$,
\begin{equation}\label{eq:population-matching-excess}
\calL(u)-\calL(v)=\int_0^1\lambda(t)\,\E_\pi\|u(t,B_t)-v(t,B_t)\|^2\,dt .
\end{equation}
At $\pi=\pi^*$, Assumption~\ref{assump:loss} ensures the required second moment for every admissible pair. The minimizer is then $u^*$ and
\begin{equation}\label{eq:excess}
\calL_{\beta,\lambda}(u)-\calL_{\beta,\lambda}(u^*)=\int_0^1\lambda(t)\,\E_{\Dstar}\|u(t,X_t)-u^*(t,X_t)\|^2\,dt .
\end{equation}
\end{proposition}

Thus a single population regression on pairs from $\pi^*$ recovers the optimal drift. By Proposition~\ref{prop:optimal-drift}, simulating the SDE with $u^*$ from $X_0\sim P$ recovers the optimal path law $\Dstar$, the optimal source--endpoint coupling $\pi^*$, and the least favorable terminal distribution $Q^*$.

\subsection{Choice of label and time weight}\label{subsec:labels}\label{subsec:practical-labels}

\paragraph{Variance of the two labels}
At the optimal coupling, the displacement and terminal-gradient labels have the same conditional mean (Proposition~\ref{prop:bridge-labels}). 
However, their conditional variances behave very differently near the terminal time.

\begin{lemma}[Conditional variance of the bridge labels]\label{prop:variance}
Under Assumption~\ref{assump:loss}, for $(A,Y)\sim\pi^*$, at each fixed $x$ and as $t\to 1$,
\begin{equation}\label{eq:variance-main}
\begin{aligned}
V_{\rm D}(t,x)& := \operatorname{tr}\Cov(L_t^{\rm D}\mid B_t=x)=\frac{\eps d }{1-t}+O(1),\\
V_{\rm G}(t,x)& := \operatorname{tr}\Cov(L_t^{\rm G}\mid B_t=x)=\eps(1-t)\|\nabla^2 F(x)\|_F^2+o(1-t).
\end{aligned}
\end{equation}
\end{lemma}

Given $B_t=x$, the endpoint fluctuates around $x$ on the scale $\sqrt{\eps(1-t)}$. The displacement label divides this fluctuation by $1-t$, so its variance grows without bound and is not integrable in time. Using the terminal gradient removes this divergence: as $Y$ concentrates near $x$, the variance of $\nabla F(Y)$ tends to zero.

\paragraph{Hybrid labels and time weights}
In the hybrid label $L_t^\beta=(1-\beta_t)L_t^{\rm G}+\beta_t L_t^{\rm D}$, the coefficient $\beta_t$ controls how much of the displacement variance persists near the terminal time.
A similar mixture of target-score and denoising labels has been used to learn the score of a noise-perturbed distribution \cite{debortoli2024target}.

\begin{lemma}[Conditional variance upper bound]\label{lem:hybrid-variance-bound}
Under Assumption~\ref{assump:loss}, let $(A,Y)\sim\pi^*$ and let $L_F$ be a Lipschitz constant of $\nabla F$. For every deterministic coefficient $\beta_t\in[0,1]$, $0<t<1$ and $x\in\R^d$, the label in \eqref{eq:Lbeta} satisfies
\[
V_\beta(t,x):=\operatorname{tr}\Cov(L_t^\beta\mid B_t=x)
\le C(1-t)\left((1-\beta_t)L_F+\frac{\beta_t}{1-t}\right)^2,
\]
where $C$ depends only on $\ell$, $d$, $\gamma$ and $\eps$.
\end{lemma}

The time weight $\lambda$ determines how much each time contributes to the loss.
At the optimal coupling, \eqref{eq:labels} gives $\E[L_t^\beta\mid B_t=x]=u^*(t,x)$ and $\|u^*(t,x)\|\le\|\nabla F\|_\infty$. It follows from Lemma~\ref{lem:hybrid-variance-bound} that
\[
\E[\|L_t^\beta\|^2\mid B_t=x]
=\|u^*(t,x)\|^2+V_\beta(t,x)
\le C'\left(1+\frac{\beta_t^2}{1-t}\right).
\]
Averaging over $B_t$ and integrating against $\lambda(t)\,dt$ gives a finite weighted second moment under the two conditions in \eqref{eq:admissible}. In particular, if $\beta_t=O(1-t)$ as $t\to 1$, both the displacement term $\beta_t L_t^{\rm D}$ and the full label have conditional covariance trace $O(1-t)$ uniformly in $x$. Every positive integrable $\lambda$ is then admissible.

In addition to the displacement label (DB) and the terminal-gradient label (TG),
we introduce two hybrid labels of the form \eqref{eq:Lbeta}, the time-interpolated label (TI) and the (default) hybrid label (HY).
Table~\ref{tab:labels-config} summarizes the four labels and their admissible time weights.

\begin{itemize}
\item[-] {\it Displacement label (DB).}
With $\beta_t=1$, the lemma gives $V_{\rm D}(t,x)\le C/(1-t)$. A positive weight is admissible exactly when $\int_0^1\lambda(t)/(1-t)\,dt<\infty$.
The choice $\lambda(t)=1-t$ makes the loss at $u^*$ finite by offsetting the terminal divergence.

\item[-] {\it Terminal-gradient label (TG).}
With $\beta_t=0$, the lemma gives $V_{\rm G}(t,x)\le C L_F^2(1-t)$, and \eqref{eq:admissible} reduces to $\int_0^1\lambda(t)\,dt<\infty$.
We also have that $V_{\rm G}(t,x)\le L_F^2(1-t)^2 V_{\rm D}(t,x)$ when $\nabla F$ is $L_F$-Lipschitz (Lemma~\ref{lem:label-variance-comparison}).
Thus whenever $L_F(1-t)<1$, the terminal-gradient label has smaller conditional variance than the displacement label at every state of the optimal bridge. The bound also holds away from teacher equilibrium whenever the conditional endpoint law has finite second moment.

\item[-] {\it Time-interpolated label (TI).}
To interpolate linearly from displacement at the initial time to the terminal gradient at the endpoint, take $\beta_t=1-t$ in \eqref{eq:Lbeta}. This gives
\begin{equation}\label{eq:ti-label}
L_t^{\rm TI}=(1-t)L_t^{\rm D}+tL_t^{\rm G}=(Y-B_t)+t\nabla F(Y).
\end{equation}
Here $\operatorname{tr}\Cov(L_t^{\rm TI}\mid B_t=x)\le C(1-t)(tL_F+1)^2$. Since $\beta_t^2/(1-t)=1-t$, every positive integrable weight is admissible.

\item[-] {\it Default hybrid label (HY).}
We also propose $\beta_t=\gamma(1-t)/(1+\gamma(1-t))$ in \eqref{eq:Lbeta}, which gives
\begin{equation}\label{eq:hybrid}
L^{\rm H}_t = \frac{L^{\rm G}_t + \gamma(1-t)\, L^{\rm D}_t}{1+\gamma(1-t)} = \frac{\nabla F(Y) + \gamma\,(Y - B_t)}{1+\gamma(1-t)}.
\end{equation}
One motivation for this particular coefficient is exact cancellation in the unit-curvature quadratic case. When $\ell(y)=c^\top y-\|y\|^2/2$, the numerator in \eqref{eq:hybrid} reduces to $\gamma(c-B_t)$, so the conditional variance is zero at every bridge time (Lemma~\ref{lem:hybrid-quadratic}).
Since $\beta_t=O(1-t)$ as $t\to 1$, Lemma~\ref{lem:hybrid-variance-bound} gives $\operatorname{tr}\Cov(L_t^{\rm H}\mid B_t=x)=O(1-t)$ uniformly in $x$, and \eqref{eq:admissible} holds for every positive integrable time weight.
The uniform weight $\lambda\equiv1$ yields the unweighted integrated squared drift error as the excess loss in \eqref{eq:excess}.
\end{itemize}

The three time weights $1-t$, $1$ and $1/(2\sqrt{1-t})$ give decreasing, uniform and increasing weight to the squared error as $t$ approaches the endpoint. All three are admissible for TG, TI and HY. 

\begin{table}[t]
\centering\small
\renewcommand{\arraystretch}{1.25}
\setlength{\tabcolsep}{5pt}
\begin{tabular}{@{}lcccc@{}}
\toprule
 & $\beta_t$ & Label $L^\beta_t$ & $\lambda$ in experiments & Admissible weights \\
\midrule
DB & $1$ & $(Y-B_t)/(1-t)$ & $1-t$ & $\dfrac{\lambda(t)}{1-t}\in L^1$ \\
TG & $0$ & $\nabla F(Y)$ & $1$ & $\lambda\in L^1$ \\
TI & $1-t$ & $(Y-B_t)+t\nabla F(Y)$ & $1$ & $\lambda\in L^1$ \\
HY & $\frac{\gamma(1-t)}{1+\gamma(1-t)}$ & $\frac{\nabla F(Y)+\gamma(Y-B_t)}{1+\gamma(1-t)}$ & $1,\ 1-t,\ \frac{1}{2\sqrt{1-t}}$ & $\lambda\in L^1$ \\
\bottomrule
\end{tabular}
\caption[Bridge labels and time weights]{Bridge labels and time weights. DB, TG, TI and HY denote the displacement, terminal-gradient, time-interpolated and default hybrid labels, respectively.
The fourth column lists the weights used in Section~\ref{sec:exp}. In the last column $\lambda>0$ and $L^1=L^1(0,1)$.}
\label{tab:labels-config}
\end{table}

\subsection{Theoretical error guarantees}\label{subsec:guarantee}

To analyze the error in the generated LFD by the SDE with learned drift,
we first consider the error of student matching to  a teacher at equilibrium,
that is, the source-endpoint pairs $(A,Y) \sim \pi^*$.  
We then quantify the effect of using a teacher coupling $\pi$ that differs from $\pi^*$.
Our analysis gives population guarantees, 
taking the fitted drift as given and leaving network approximation, stochastic training and time discretization in integrating the SDE during generation outside the scope.

\paragraph{Student error}

Suppose the teacher draws pairs $(A,Y)\sim\pi^*$.
We define the \emph{matching error} of the student drift $u$ by
\[
\delta_*(u):=\int_0^1 \E_{\pi^*}
\|u(t,B_t)-u^*(t,B_t)\|^2\,dt.
\]
For any admissible pair $(\beta,1)$, Proposition~\ref{prop:population-bridge-matching}
gives $\delta_*(u)=\calL_{\beta,1}(u)-\calL_{\beta,1}(u^*)$.
We impose the following regularity condition on the learned drift $u$.
Let $\mathbb P^u$ denote the law of the generated process $dX_t = u(t,X_t)dt + \sqrt{\eps} dW_t$, $X_0 \sim P$. Under $\mathbb P^u$, let $\pi^u$ denote the joint law of $(X_0,X_1)$ and $Q^u$ the law of $X_1$.

\begin{assumption}[Learned drift]\label{assump:drift}
$u: [0,1]\times\R^d \to \R^d$ is measurable and has linear growth, $\|u(t,x)\| \le C_u(1+\|x\|)$, and the SDE $dX_t = u(t,X_t)dt + \sqrt{\eps} dW_t$ with $X_0 \sim P$ has a unique solution in law.
\end{assumption}

Assumption \ref{assump:drift} holds, for example, when $u$ is continuous and Lipschitz in $x$, as for a neural network with Lipschitz activations.

\begin{theorem}[KL error]\label{thm:kl}
Under Assumptions \ref{assump:loss} and \ref{assump:drift}, the matching error satisfies
\begin{equation}\label{eq:kl-identity}
\delta_*(u) = 2\eps\, \KL(\Dstar \,\|\, \mathbb P^u).
\end{equation}
Consequently, if $\delta_*(u)\le\delta$, then
\begin{equation}\label{eq:kl-bound}
\KL(Q^* \,\|\, Q^u) \le \KL(\pi^* \,\|\, \pi^u) \le \frac{\delta}{2\eps},
\qquad
{\rm TV}(Q^*, Q^u) \le {\rm TV}(\pi^*, \pi^u) \le \frac12 \sqrt{\frac{\delta}{\eps}}.
\end{equation}
\end{theorem}

The Girsanov formula relates the matching error directly to the path KL divergence in \eqref{eq:kl-identity},
as  $\Dstar = \mathbb P^{u^*}$ by Proposition~\ref{prop:optimal-drift}.
The bound \eqref{eq:kl-bound} controls both the coupling $\pi^u$ and its terminal marginal. It requires no Lipschitz condition on $u$, and degrades as $\eps \to 0$, where the problem approaches unregularized OT.

For the Wasserstein-2 distance, we assume instead that the learned drift is Lipschitz.

\begin{theorem}[Wasserstein error]\label{thm:w2}
Under Assumption \ref{assump:loss}, suppose $u$ is continuous on $[0,1]\times\R^d$ and $L_u$-Lipschitz in $x$ uniformly in $t$. If $\delta_*(u)\le\delta$, then
\begin{equation}\label{eq:w2-bound}
\W(Q^u, Q^*) \le \W(\pi^u, \pi^*) \le c(L_u) \sqrt{\delta},
\qquad c(L) = \Big(\frac{e^{2L}-1}{2L}\Big)^{1/2} \le e^{L},
\end{equation}
where $c(0)=1$. 
\end{theorem}

The proof is a synchronous coupling of the two SDEs with the same initial point and Brownian motion, as in the strong error analysis of SDEs \cite{higham2001algorithmic}. The rate $\sqrt{\delta}$ cannot be improved in general: if $\ell \equiv 0$, so that $u^* = 0$, and $u \equiv e$ for a constant vector $e$, then the matching error is $\delta = \|e\|^2$ and $Q^u$ is $Q^*$ shifted by $e$, so that $\W(Q^u,Q^*) = \sqrt{\delta}$. For fixed $L_u$, the factor $c(L_u)$ has no explicit dependence on $\eps$, but it grows exponentially with $L_u$.

\begin{remark}[Time weights]\label{rk:weights}
For an admissible pair $(\beta,\lambda)$ with $\lambda(t)\geq\lambda_0>0$, a weighted excess loss of at most $\delta$ implies $\delta_*(u)\leq\delta/\lambda_0$ by \eqref{eq:excess}, so Theorems~\ref{thm:kl} and~\ref{thm:w2} apply with this bound. This includes $\lambda(t)=1/(2\sqrt{1-t})$, for which $\lambda_0=1/2$. For $\lambda(t)=1-t$, a vanishing weighted excess loss alone does not ensure convergence of the generated terminal distribution. Appendix~\ref{app:critical} gives a counterexample and derives KL and Wasserstein bounds under additional control of the drift.
\end{remark}

\paragraph{Teacher error}
Let $\pi$ be a teacher coupling with source marginal $P$. When $\pi\ne\pi^*$, the teacher is out of equilibrium.
For a bridge label $L_t^\beta$ in \eqref{eq:Lbeta},
let $u_\pi(t,x)=\E_\pi[L_t^\beta\mid B_t=x]$ be its regression under $\pi$, assuming the label has finite second moment at each $0<t<1$. Away from equilibrium, $u_\pi$ can depend on the label. Define the student's matching error on this teacher's data by 
\[
\delta_\pi(u):=\int_0^1 \E_\pi\bigl\|u(t,B_t)-u_\pi(t,B_t)\bigr\|^2\,dt .
\]
At each $0<t<1$, the conditional-mean identity for $u_\pi$ shows that $\E_\pi\|u(t,B_t)-u_\pi(t,B_t)\|^2$ is the excess squared loss at that time,
and integrating these pointwise differences gives $\delta_\pi(u)$.
Whenever the two integrated losses are finite, $\delta_\pi(u)=\calL_\pi(u)-\calL_\pi(u_\pi)$, where $\calL_\pi(v)=\int_0^1\E_\pi\|v(t,B_t)-L_t^\beta\|^2\,dt$.
Thus $\delta_\pi(u)$ vanishes for a student that fits $u_\pi$ exactly, even when $u_\pi$ differs from $u^*$. At equilibrium, \eqref{eq:labels} gives $u_{\pi^*}=u^*$ and $\delta_{\pi^*}(u)=\delta_*(u)$ for every bridge label in \eqref{eq:Lbeta}.

\begin{proposition}[Teacher error]\label{prop:teacher}
Under Assumptions~\ref{assump:loss} and~\ref{assump:drift}, suppose $K_u\ge\max\{\|u\|_\infty,\|\nabla F\|_\infty\}$ is finite and $\E_\pi\|Y-A\|^2<\infty$. For every bridge label \eqref{eq:Lbeta},
\[
\KL(Q^*\,\|\,Q^u) \le \KL(\pi^*\,\|\,\pi^u) \le \KL(\Dstar\,\|\,\mathbb P^u)
\le \frac{\delta_\pi(u)+C\sqrt{{\rm TV}(\pi,\pi^*)}}{2\eps},
\]
where $C$ depends only on $K_u$, $d\eps$, and the second moments of $Y-A$ under $\pi$ and $\pi^*$. If $\|L_t^\beta\|\le K_u$ under both couplings, the teacher term in the numerator is at most $8K_u^2\,{\rm TV}(\pi,\pi^*)$, even without the second-moment assumption on $Y-A$ under $\pi$.
\end{proposition}

The general bound applies to the displacement and hybrid labels. For pure displacement, the raw loss can diverge near $t=1$, so one takes the difference of the two squared losses at each time before integrating. The terminal-gradient label is bounded and gives the linear TV bound. 
With \(\mathbb E_\pi\|Y-A\|^2\) uniformly bounded over the teacher couplings, the teacher term in this perturbation bound is small when \(\pi\) is close to \(\pi^*\) in total variation.
Section~\ref{sec:iterative-bm} further studies how the coupling evolves over successive rounds 
by using the learned drift to initialize the next round of conditional MCMC.

\section{A family of problems across reward and entropy parameters}\label{sec:multi}

In applications, one is interested in the worst-case distributions for a range of $(\gamma,\eps)$, which correspond to different sizes of the ambiguity set and different amounts of smoothing. Applying Section \ref{sec:fixed} to each $(\gamma,\eps)$ separately would require a separate teacher and a separate generator. In this section, we show that the optimal drifts of the whole family are given by one field of two parameters.
 This structure benefits both sides of the method: the teachers at different temperatures can be coupled by replica exchange, and one student network can be trained on the data pooled over the family.  
 The error guarantee of Section \ref{subsec:guarantee} also extends to the pooled training objective of the student matching. 
 All proofs are in Appendix~\ref{app:proofs-multi}.

\subsection{Joint parametrization of drift}\label{subsec:reduction}

For $\tau \ge 0$ and $\nu > 0$, define
\begin{equation}\label{eq:V}
V(\tau, x; \nu) = \nu \log \E_{Z \sim \calN(0,I_d)} \exp\Big\{ \frac{1}{\nu} \ell\big(x + \sqrt{\nu\tau}\, Z\big) \Big\},
\qquad b(\tau, x; \nu) = \nabla_x V(\tau, x; \nu).
\end{equation}

\begin{proposition}[Time--temperature reduction]\label{prop:reduction}
Under Assumption \ref{assump:loss}, for all $\gamma, \eps > 0$ and $t \in [0,1]$,
\begin{equation}\label{eq:reduction}
u^*_{\gamma,\eps}(t,x) = \gamma\, b\big(\gamma(1-t), x; \eps/\gamma\big).
\end{equation}
Moreover, for $(A,Y) \sim \pi^*_{\gamma,\eps}$, the reduced forms of the terminal-gradient label \eqref{eq:label-LG} and the displacement label in \eqref{eq:bridge}
\begin{equation}\label{eq:reducedlabels}
G = \frac{L^{\rm G}_t}{\gamma} = \nabla \ell(Y), \qquad D = \frac{L^{\rm D}_t}{\gamma} = \frac{Y - B_t}{\gamma(1-t)}
\end{equation}
satisfy $\E[G \mid B_t = x] = \E[D \mid B_t = x] = b\big(\gamma(1-t), x; \eps/\gamma\big)$ for $0<t<1$.
\end{proposition}

We call $\tau = \gamma(1-t)$ and $\nu = \eps/\gamma$ the reduced time and the reduced temperature; $\tau$ is the remaining time $1-t$ rescaled by $\gamma$. The reward parameter is thus absorbed into the remaining time: by \eqref{eq:V}, $V(\tau,\cdot;\nu)$ is a smoothing of the loss $\ell$ by a Gaussian of variance $\nu\tau$ on the exponential scale $1/\nu$, and a larger $\gamma$ corresponds to a longer smoothing horizon $\tau$ of the same loss. Thus the three variables $(t,\gamma,\eps)$ of the drifts reduce to the two variables $(\tau,\nu)$ of $b$, besides $x$. The drift at $(\gamma,\eps)$ uses $b$ on the segment $\{(\tau, \eps/\gamma): 0 \le \tau \le \gamma\}$, and two parameter pairs with the same ratio $\nu = \eps/\gamma$ use the same field on the shorter of their two segments. Note also that $b$ does not depend on the reference $P$; the reference only determines where the bridge states, and hence the training data, are located.

\begin{remark}[Relation to the Hamilton--Jacobi equation]\label{rk:hj}
By the Cole--Hopf transform, $V$ solves the viscous Hamilton--Jacobi equation $\partial_\tau V = \frac{\nu}{2}\Delta V + \frac12\|\nabla V\|^2$ with $V(0,x;\nu) = \ell(x)$, since $e^{V/\nu}$ solves the heat equation $\partial_\tau \Phi = \frac{\nu}{2}\Delta\Phi$. Thus $\gamma V(\gamma(1-t),x;\eps/\gamma) = \eps\log h_t(x)$ is minus the value function of the control problem \eqref{eq:control} started at $(t,x)$, and Proposition \ref{prop:reduction} expresses the scaling of this value function in $(\gamma,\eps)$. The same envelope appears in the Hamilton--Jacobi-based proximal operator of \cite{osher2023hamilton}. We do not use the equation in the algorithm: the field $b$ is learned by regression, not by solving a PDE.
\end{remark}

\subsection{Teacher: replica exchange across temperatures}\label{subsec:teacher}

\paragraph{Replica-exchange updates}
For an anchor $a$ and a reward parameter $\gamma$, 
the conditional targets \eqref{eq:teacher} at different $\eps$ are
\[
r_{\eps}(y \mid a) \propto e^{U_{a,\gamma}(y)/\eps},
\]
as in \eqref{eq:rya-Uagamma}, with the potential $U_{a,\gamma}$ not depending on $\eps$. 
They are tempered versions of one potential, with $\eps$ playing the role of the temperature. Tempered targets are the setting of replica exchange (parallel tempering) \cite{swendsen1986replica}. At each $(a,\gamma)$, we run $R$ MALA chains at temperatures $\eps_1 < \cdots < \eps_R$, which we call temperature legs. We advance each leg by the MALA update \eqref{eq:mala} and periodically propose to swap the states of adjacent legs $j$ and $j+1$, accepting with probability $\min\{1, e^{\Delta}\}$, where
\begin{equation}\label{eq:swap}
\Delta = \Big(\frac{1}{\eps_j} - \frac{1}{\eps_{j+1}}\Big) \big[ U_{a,\gamma}(y_{j+1}) - U_{a,\gamma}(y_j) \big].
\end{equation}
We use a randomly shifted temperature ladder for each anchor. Across these shifts, the sampling distribution of the temperature legs covers the interval $[\eps_{\min},\eps_{\max}]$ continuously. Swaps are only between legs with the same $(a,\gamma)$.

\paragraph{Equilibrium at each temperature}
Each MALA step and each swap preserves the product $\prod_{j=1}^{R} r_{\eps_j}(y_j\mid a)$ of the conditional targets over the legs, and so does their composition. Over a full update cycle, accepted Gaussian MALA moves and swaps give a transition component with positive density everywhere. The chain is therefore irreducible and aperiodic, and at each $(a,\gamma,\eps_j)$ the endpoint law converges to $r_{\eps_j}(\cdot\mid a)$. In the usual use of replica exchange, only the coldest chain is of interest, and the hotter replicas are an auxiliary cost. Here, every leg targets the conditional endpoint law for a member of the family, and by Proposition \ref{prop:reduction}, its pairs are training data for the same field $b$ at $\nu = \eps_j/\gamma$. Thus the replicas that help the cold chains mix are not wasted, and the temperature ladder is at the same time the set of entropy levels that the student learns.

We also propose a warm start for the teacher across the $(\gamma,\eps)$ family. 
We begin with the weakest reward tilt and proceed to larger $\gamma$. 
At each anchor, we use the endpoint of each chain at $(\gamma_h,\eps_j)$ to initialize its counterpart at $(\gamma_{h+1},\eps_j)$. Section~\ref{subsec:warm} gives the details.

\paragraph{Mixing across modes}
At fixed $a$ and $\gamma$, lowering $\eps$ concentrates the conditional target near the maximizers of $U_{a,\gamma}$. When the target is multimodal, transitions between modes can be infrequent under local MALA updates based on \eqref{eq:mala}. A state that reaches a different basin at a higher temperature can enter the cold leg through a swap. Appendix~\ref{app:teacher-exchange} illustrates this mixing benefit in a symmetric double well. The target assigns half its mass to each well, and all cold chains start in the right well. After 1,024 steps, $49.3\%$ of the cold endpoints occupy the initially empty well with exchange, compared with $0\%$ when swaps are disabled.

\subsection{Student: joint learning across the family}\label{subsec:student}

\paragraph{Joint learning of drift}
Following Proposition~\ref{prop:reduction}, we represent the drifts throughout the family by one network $b_\theta(\tau,x,\nu)$ through the induced drift
\begin{equation}\label{eq:induced}
u_\theta(t, x; \gamma,\eps) := \gamma\, b_\theta\big(\gamma(1-t),\, x,\, \eps/\gamma\big), \qquad t\in[0,1].
\end{equation}
Let $\rho$ be the training distribution of $(\gamma,\eps)$. At each parameter pair, draw $(A,Y)\sim\pi^*_{\gamma,\eps}$ from the equilibrium teacher and form the bridge state $B_t$ in \eqref{eq:bridge} and label $L_t^\beta$ in \eqref{eq:Lbeta}. For an admissible $(\beta,\lambda)$, with $\beta$ allowed to depend on $(\gamma,\eps)$, averaging the matching loss \eqref{eq:matching} of a drift $u$ over the family gives
\begin{equation}\label{eq:student-loss}
\calL_\rho(u) = \E_{(\gamma,\eps)\sim\rho}\Big[ c(\gamma,\eps) \int_0^1 \lambda(t)\, \E_{\pi^*_{\gamma,\eps}}\big\| u(t, B_t;\gamma,\eps) - L^\beta_t \big\|^2 dt \Big],
\end{equation}
where $c(\gamma,\eps) > 0$ weights the loss at each parameter pair and $\lambda(t) > 0$ is a time weight. We train the shared network by minimizing $\calL_\rho(u_\theta)$ over $\theta$.

Teacher data from all parameter pairs can be pooled to train the same field. By Proposition~\ref{prop:reduction}, at every $(\gamma,\eps)$ and $0<t<1$, the conditional mean of $L_t^\beta/\gamma$ given $B_t=x$ is $b(\gamma(1-t),x;\eps/\gamma)$. Thus, whenever the pooled risk is finite, the optimal drift family $u^*$ induced by $b$ in \eqref{eq:reduction} minimizes \eqref{eq:student-loss}, and the weights determine how errors across parameters and times are balanced. At a new pair $(\gamma,\eps)$, we generate samples without retraining by integrating the SDE with the drift in \eqref{eq:induced}. 

\paragraph{Error guarantee}
Following Section~\ref{subsec:guarantee}, we write $\mathbb P^u_{\gamma,\eps}$ for the path law induced by $u$ at $(\gamma,\eps)$. Under this law, $\pi^u_{\gamma,\eps}$ denotes the joint law of $(X_0,X_1)$ and $Q^u_{\gamma,\eps}$ the law of $X_1$. The corresponding laws under $\Dstar_{\gamma,\eps}$ are $\pi^*_{\gamma,\eps}$ and $Q^*_{\gamma,\eps}$. Averaging the KL identity in Theorem~\ref{thm:kl} over $\rho$ gives the following error guarantee.

\begin{corollary}[Pooled matching error]\label{cor:pooled}
Under Assumption~\ref{assump:loss}, take $\lambda\equiv1$ in \eqref{eq:student-loss}. Suppose that for $\rho$-almost every $(\gamma,\eps)$, the pair $(\beta,1)$ is admissible and the drift $u(\cdot\,;\gamma,\eps)$ satisfies Assumption~\ref{assump:drift}. If $\calL_\rho(u)$ and $\calL_\rho(u^*)$ are finite, then
\[
\begin{aligned}
\calL_\rho(u)-\calL_\rho(u^*)
&= \E_{(\gamma,\eps)\sim\rho}\!\left[2\eps\,c(\gamma,\eps)\,\KL\big(\Dstar_{\gamma,\eps}\,\|\,\mathbb P^u_{\gamma,\eps}\big)\right]
\\
&\geq \E_{(\gamma,\eps)\sim\rho}\!\left[2\eps\,c(\gamma,\eps)\,\KL\big(\pi^*_{\gamma,\eps}\,\|\,\pi^u_{\gamma,\eps}\big)\right]\\
&\geq \E_{(\gamma,\eps)\sim\rho}\!\left[2\eps\,c(\gamma,\eps)\,\KL\big(Q^*_{\gamma,\eps}\,\|\,Q^u_{\gamma,\eps}\big)\right].
\end{aligned}
\]
\end{corollary}

To extend the bound to admissible nonuniform time weights $\lambda$, we can again adopt the argument in Remark~\ref{rk:weights} for weights bounded away from zero and then average over the training parameters, or, for $\lambda(t)=1-t$, average the bounds of Appendix~\ref{app:critical} under its additional drift assumptions.

\section{Iterative conditional bridge matching}\label{sec:iterative-bm}

The main bridge-matching results in Sections~\ref{sec:fixed} and~\ref{sec:multi} assume that  the teacher samples from the optimal coupling $\pi^*$.
In practice, the conditional MCMC chains may  be out of equilibrium.
In this section, we use the learned drift to generate the starting coupling for the next round of conditional MCMC,
which leads to an iterative version of our algorithm. 
We prove that, under population matching of the displacement label and other theoretical assumptions, the resulting couplings converge to \(\pi^*\) over successive rounds.

\subsection{Updating source-endpoint coupling by learned drift}\label{subsec:iterative-refinement}
We consider fixed $(\gamma,\eps)$ for simplicity.
In round $k>1$, we use the drift $u_{k-1}$ fitted in the previous round to initialize the teacher.
For each new source $A\sim P$, we simulate the SDE of Section~\ref{subsec:guarantee} with drift $u_{k-1}$ from $X_0=A$ and set $Y_{k-1}=X_1$. This gives the starting pairs $(A,Y_{k-1})\sim\pi_{k-1}$.
The first round can start from a prescribed coupling $\pi_0$ with the first marginal \(P\).
Given its starting pairs, each round proceeds in two steps.

\begin{itemize}

\item Teacher update.
Holding $A$ fixed, we advance the starting endpoint by $m_k\ge1$ steps of the conditional MALA kernel $K_A$ in \eqref{eq:mala}. Denote the updated endpoint by $\widetilde Y_k$ and the law of $(A,\widetilde Y_k)$ by $\widetilde\pi_k$.

\item Student update.
We fit $u_k$ by Brownian-bridge matching on the updated pairs $(A,\widetilde Y_k)$.
We use the matching loss \eqref{eq:matching} evaluated under $\widetilde\pi_k$ with the same choice of labels and time weights as in Section~\ref{subsec:labels}.
\end{itemize}

To save time in practice, one can adopt the streaming scheme in Section~\ref{subsec:joint} where the student fits $u_k$ on incoming batches while the teacher chains advance.

For theoretical analysis, we write the iteration in terms of the coupling laws $\pi_k$. The teacher update gives
\begin{equation}\label{eq:iterative-teacher}
  \widetilde\pi_k(da,d\widetilde y)=P(da)\int\pi_{k-1}(dy\mid a)\,K_a^{m_k}(y,d\widetilde y).
\end{equation}
Given a teacher pair $(A,\widetilde Y_k)\sim\widetilde\pi_k$,
we construct the bridge state $B_t$ as in \eqref{eq:bridge} and the label  $L_t^\beta$ from \eqref{eq:Lbeta} for the student matching.
In practice, the student fit is imperfect due to using finite samples and neural network training.
For the analysis, we introduce an idealized assumption on exact student matching.

Specifically, we have shown in Section~\ref{subsec:markov} that for any time weight $\lambda>0$ such that $(\beta,\lambda)$ is admissible in \eqref{eq:admissible} and $L_t^\beta$ has finite $\lambda$-weighted second moment under $\widetilde\pi_k$, 
the exact minimizer of the population loss in \eqref{eq:matching} evaluated under $\widetilde\pi_k$ 
equals the conditional mean in \eqref{eq:population-matching-drift} (Proposition~\ref{prop:population-bridge-matching}). 
For the chosen label, this mean is the same for every such $\lambda$.
\begin{assumption}[Exact population matching]\label{assump:exact-population}
For a chosen label $L_t^\beta$, in each round $k$, the student learns the drift
\[
 u_k(t,x)
 =\E_{\widetilde\pi_k}[L_t^\beta\mid B_t=x]
\]
for $dt\,\operatorname{Law}_{\widetilde\pi_k}(B_t)(dx)$-a.e. $(t,x)$ in $(0,1)\times\R^d$.
\end{assumption}

Simulating the SDE with the fitted drift $u_k$ gives the next starting coupling
\[
 \pi_k=\operatorname{Law}(A,Y_k), \qquad A=X_0\sim P,\quad Y_k=X_1^{u_k},
\]
with endpoint marginal $q_k=\operatorname{Law}(Y_k)$. Each endpoint retains its own source $A$, which determines the conditional kernel $K_A$ in the next round.

Our method in Section~\ref{sec:fixed} can be viewed as the single-round case with $\widetilde\pi_1=\pi^*$.
In this idealized case, 
by Proposition~\ref{prop:population-bridge-matching}  
we know that 
for every admissible pair $(\beta,\lambda)$ the exact student recovers $u^*$.
Now at intermediate couplings when $\widetilde \pi_k \neq \pi^*$,
different labels can give different conditional means $u_k$,
and lead to different sequences of $\pi_k$.
We will show in Section~\ref{subsec:iterative-convergence} that the sequence $\pi_k \to \pi^*$ for the displacement label.
This suggests that the next MCMC block can start from the coupling generated by the learned SDE without losing progress in reducing the KL divergence to $\pi^*$, at the cost of simulating fresh SDE trajectories for each subsequent round.
Section~\ref{subsec:reward-tilted} discusses this trade-off and relates the iteration to Adjoint Sampling and flow-based MCMC.

\subsection{Convergence and rates}\label{subsec:iterative-convergence}

We first show that $(u^*,\pi^*)$ is a fixed point of the exact update in the iteration.

\begin{proposition}[Optimal fixed point]\label{prop:iterative-fixed}
Under Assumption \ref{assump:loss},
suppose $(\beta,\lambda)$ is an admissible pair in \eqref{eq:admissible}.
Then $(u^*,\pi^*)$ is a fixed point of 
the population iteration with teacher update \eqref{eq:iterative-teacher} and exact student matching for $L_t^\beta$ as in Assumption~\ref{assump:exact-population}.
\end{proposition}

To study convergence over the iterations, we write
\[ 
D(\pi)=\KL(\pi\|\pi^*).
\]
 For a given input coupling, the teacher always uses the same conditional MALA kernel as in  \eqref{eq:iterative-teacher}.
 Since this kernel preserves $\pi^*$, the relative entropy chain rule \cite{dupuis1997weak} implies that the MALA update cannot increase $D$. The strictness of the inequality is shown in the next lemma.
 \begin{lemma}[KL decrease of MALA]\label{lem:teacher-kl-decrease}
Under Assumption~\ref{assump:loss}, fix a step size $\eta>0$ and let $K$ denote one MALA step on the pair $(A,Y)$, with $A$ held fixed. For every coupling $\pi$ with first marginal $P$ and $D(\pi)<\infty$, and every integer $m\ge1$, we have
\[
 D(\pi K^m)\le D(\pi),
\]
with equality if and only if $\pi=\pi^*$.
\end{lemma}
  
 Consider matching using the displacement label  \eqref{eq:bridge}, i.e., $\beta\equiv1$, 
 $L_t^{\rm D}=(\widetilde Y_k-B_t)/(1-t)$.
 For $L_t^{\rm D}$, the student drift in Assumption~\ref{assump:exact-population} is the drift of the Markov projection of the teacher's Brownian-bridge mixture (Remark~\ref{rk:markov}).
We show in Lemma \ref{lem:displacement-projection} 
that the student preserves the teacher's endpoint marginal, $q_k=\operatorname{Law}(\widetilde Y_k)$, and satisfies $D(\pi_k)\le D(\widetilde\pi_k)$. 

We introduce a class of drifts that are square-integrable along the trajectories they generate \cite{fleming2006controlled}.
Let $\mathcal A(P,\eps)$ denote the class of Borel feedback drifts $u$ for which the SDE $dX_t=u(t,X_t)\,dt+\sqrt{\eps}\,dW_t$, with $X_0\sim P$, has a weak solution with $
  \E \int_0^1\|u(t,X_t)\|^2\,dt<\infty$, and this solution is unique in law among weak solutions with finite energy; denote it $M^u$.
In particular, every drift satisfying Assumption~\ref{assump:drift} belongs to this class by the linear growth bound and that $P\in\calP_2(\R^d)$.
In the proof of Lemma~\ref{lem:displacement-projection}, we use $D(\pi)<\infty$ to show that the drift obtained by exact displacement matching to the teacher coupling $\pi$ belongs to $\mathcal A(P,\eps)$.

\begin{lemma}[Exact displacement matching]\label{lem:displacement-projection}
Under Assumption~\ref{assump:loss}, let $\pi$ be a teacher coupling with first marginal $P$ and $D(\pi)<\infty$. Let $B_\pi$ be its Brownian-bridge lift and $v$ its displacement regression, as defined in \eqref{eq:population-matching-drift} with $\beta\equiv1$. 
Then $v\in\mathcal A(P,\eps)$, and $M^v$ is Markov and has the same one-time marginals as $B_\pi$, with
$
 (M^v)_t=(B_\pi)_t$ for every $t\in[0,1]$.
Its endpoint coupling $(M^v)_{01}=\operatorname{Law}_{M^v}(X_0,X_1)$ satisfies
\begin{equation}\label{eq:displacement-projection}
D\big((M^v)_{01}\big)\le \KL(M^v\|\Dstar)\le D(\pi).
\end{equation}
\end{lemma}
This is the entropy inequality for Markov projection used in bridge matching \cite[Lemma~6]{shi2023diffusion}.

\begin{theorem}[Convergence and rates for displacement matching]\label{thm:iterative-db}
Under Assumption~\ref{assump:loss}, consider the exact displacement-label iteration with the MALA kernel \eqref{eq:mala}, a fixed step size $\eta>0$, and block lengths $m_k\ge1$. Suppose $\pi_0$ has first marginal $P$ and $D(\pi_0)<\infty$. 
In each round, let $u_k$ be the student drift in Assumption~\ref{assump:exact-population} with $\beta\equiv1$, and let $\pi_k=(M^{u_k})_{01}$.

(i) Weak convergence. 
Each round satisfies
\[
 D(\pi_k)\le D(\widetilde\pi_k)<D(\pi_{k-1})
 \qquad\text{whenever }\pi_{k-1}\ne\pi^*,\quad k\ge1.
\]
The couplings $\pi_k$ converge weakly to $\pi^*$, and their endpoint marginals $q_k$ converge weakly to $Q^*$. 
For each fixed block length $m\ge1$, $\pi^*$ is the unique fixed point among couplings $\pi$ with first marginal $P$ and $D(\pi)<\infty$. At $\pi^*$, the matched drift agrees with $u^*$ for almost every $t$ and $\Dstar_t$-almost every $x$. 

(ii) Geometric rate. 
Suppose in addition that there is a uniform contraction factor $\rho_{\mathrm M}\in(0,1)$ such that every teacher block satisfies
\begin{equation}\label{eq:iterative-teacher-contraction}
 D(\widetilde\pi_k)\le\rho_{\mathrm M} D(\pi_{k-1}),\qquad k\ge1.
\end{equation}
Then, for every $k\ge0$,
\begin{equation}\label{eq:iterative-db-kl-rate}
 \KL(q_k\|Q^*)\le D(\pi_k)\le\rho_{\mathrm M}^kD(\pi_0).
\end{equation}
In particular, for $0<\eta<2$ in \eqref{eq:mala}, one may take
\[
 \rho_{\mathrm M}
 =1-\eta(2-\eta)(1-\eta/2)^{d/2}
 \exp\!\left(-\frac{\sup F-\inf F}{\eps}
             -\frac{\|\nabla F\|_\infty^2}{2\eps}\right),
\]
and \eqref{eq:iterative-db-kl-rate} holds with exponent $N_k=\sum_{j=1}^k m_j$ in place of $k$.
\end{theorem}

By Pinsker's inequality, part (ii) also gives total variation convergence of both the coupling and the endpoint marginal, with errors at most $\sqrt{\rho_{\mathrm M}^kD(\pi_0)/2}$.
Part (i) uses strict MALA dissipation, its lower semicontinuity, and weak compactness of entropy sublevels.
For MALA, prior work gives criteria for geometric ergodicity~\cite{roberts1996exponential} and mixing bounds for strongly log-concave targets~\cite{pmlr-v134-chewi21a}.
For our conditional targets and $0<\eta<2$, the explicit teacher bound follows from a comparison of one-step entropy losses (cf.~\cite{raginsky2016strong} for discrete channels) and the classical Ornstein--Uhlenbeck entropy contraction~\cite{ledoux2015stein}.
Lemma~\ref{lem:displacement-projection} transfers the teacher's bound to the student in part (ii).
For $\eta\ge2$, the rate remains conditional on \eqref{eq:iterative-teacher-contraction}.
Note that for a given total number of MALA steps, the explicit geometric KL bound in part (ii) is the same as for conditional MALA alone. The fitted student drift lets us initialize chains at new source points without repeating the earlier MCMC rounds, see Section~\ref{subsec:reward-tilted}.

For other choices of the matching label, Lemma~\ref{lem:teacher-kl-decrease} still applies because the teacher uses the same MALA kernel for a given input coupling. The student bound $D(\pi_k)\le D(\widetilde\pi_k)$ in Lemma~\ref{lem:displacement-projection}, however, relies on the displacement regression being the drift of the teacher's Markov projection. Although $(u^*,\pi^*)$ remains a fixed point for every admissible choice of label by Proposition~\ref{prop:iterative-fixed}, the matched drift at an intermediate teacher coupling $\widetilde\pi_k\ne\pi^*$ can differ between different labels. Additional assumptions could yield convergence results for other labels, and we postpone the analysis here.

\subsection{Connections to diffusion and flow-based MCMC}\label{subsec:reward-tilted}

\paragraph{Connection to Adjoint Sampling}
Given a target density known up to its normalizing constant, Adjoint Sampling seeks a diffusion that starts from a fixed point and has the target as its terminal law \cite{havens2025adjoint}.
It learns the drift of the corresponding Schr\"odinger bridge by alternating two steps.
The current diffusion generates endpoints, and a regression then updates the drift using intermediate states drawn from the reference bridges and a terminal-cost gradient evaluated at each endpoint.
To relate this procedure to ours, fix $P=\delta_a$, take the Brownian reference with variance rate $\eps$, and choose the target density $r^*(\cdot\mid a)$ from \eqref{eq:teacher}.
The terminal cost in Adjoint Sampling is then
\[
\log\frac{G_\eps(y-a)}{r^*(y\mid a)}
=-\frac{F(y)}{\eps}+\log h_0(a).
\]
In our drift parametrization, this gives the terminal-gradient label $\nabla F(Y)$.
Both iterations generate $Y$ from the current diffusion, and our teacher then advances $Y$ by conditional MALA before matching.
Omitting this step makes our exact terminal-gradient update coincide, at every round, with the population Adjoint Sampling update.

\paragraph{Learned diffusion in MCMC}
The iterative scheme in Section~\ref{subsec:iterative-refinement} uses the learned drift to initialize conditional MCMC.
The fitted SDE generates a fresh endpoint from \(X_0=a\) to initialize the next run of \(K_a\) at the same \((\gamma,\varepsilon)\). 
The student thus amortizes the cost of the preceding MCMC blocks by using the same fitted drift to initialize chains at new source points without repeating those blocks for each draw. Initializing short MCMC runs from a generator and fitting the generator to their output also appears in amortised MCMC \cite{li2017amortised}.
The fitted diffusion can also propose nonlocal moves during the next round of conditional MCMC, as in flow-based MCMC~\cite{gabrie2022adaptive,cabezas2024markovian}. 
In Markovian flow matching, the proposal is obtained by mapping the current state to the flow's reference space, perturbing it there, and mapping it back~\cite{cabezas2024markovian}. 
For our diffusion, the Metropolis--Hastings correction can be performed on path space~\cite{chen2026stochastic}. 
In preliminary tests on synthetic examples, we observed that these proposals produced moves between modes but showed no consistent gain in efficiency over MALA with replica exchange across $\eps$ levels.

\paragraph{Exploration and the single-round algorithm} 
Our teacher uses two mechanisms to improve exploration across the parameters $\gamma$ and $\eps$.
First, our small-$\gamma$ initialization corresponds to the weak-tilt end of a reward annealing path. At fixed $a$ and $\varepsilon$, multiplying the reward in \eqref{eq:teacher} by $s\in[0,1]$ amounts to replacing $\gamma$ by $s\gamma$. The resulting path runs from the Gaussian reference $\calN(a,\varepsilon I_d)$ to the desired conditional law. Explicit tilt matching uses samples at one tilt to update the generative velocity field at the next \cite{potaptchik2026tilt}. Interacting particle guidance accounts for reward reweighting by moving particles with a corrective drift \cite{kalaivanan2026interacting}. In our teacher, the endpoints sampled at a smaller $\gamma$ provide starting points for conditional MCMC at the next reward level (Section~\ref{subsec:warm}).
The second uses replica exchange across $\varepsilon$ at fixed $(a,\gamma)$ (Section~\ref{subsec:teacher}). 
The effect of exchange on mixing across modes is shown using a double-well  example in Figure~\ref{fig:teacher-exchange} in Appendix~\ref{app:teacher-exchange}. Every temperature leg also supplies training pairs for the corresponding parameters.

We conducted preliminary experiments on a multimodal DRO example and found no consistent benefit from regenerating endpoints and refitting the student between teacher blocks.
We therefore use the single-round design in Algorithm~\ref{alg:m2a}, streaming pairs to the student while the teacher chains advance.

\section{Algorithm in practice}\label{sec:algorithm}

Sections~\ref{sec:fixed}--\ref{sec:multi} provide the bridge-matching objective and a shared representation of the drift across parameter pairs $(\gamma,\eps)$. We now describe how we sample teacher endpoints and train the student in our experiments, which use a single round of the iterative scheme in Section~\ref{sec:iterative-bm}. Algorithm~\ref{alg:m2a} summarizes the procedure. We detail two implementation choices: how we warm start the teacher chains from smaller to larger $\gamma$ (Section~\ref{subsec:warm}), and how we train the student on successive batches of source--endpoint pairs as the teacher chains continue to evolve (Section~\ref{subsec:joint}).

\begin{algorithm}[t]
\caption{Single-round conditional bridge matching across parameters}\label{alg:m2a}
\begin{algorithmic}[1]
\State Warm start the teacher in increasing $\gamma$, then advance all reward levels (Section~\ref{subsec:warm}).
\For{each epoch}
    \State Shuffle the groups and partition them into batches of whole groups.
    \For{each batch}
        \State Advance its chains by the scheduled MALA steps and temperature swaps.
        \State For each updated endpoint $Y$ at its fixed anchor $a_i$, draw a bridge time $t$ and independent $Z\sim\calN(0,I_d)$ to form $B_t$ and $L_t^\beta$ by \eqref{eq:bridge} and \eqref{eq:Lbeta}.
        \State 
        Use all endpoints in the current teacher batch to compute the sample average of \eqref{eq:student-loss} and take one Adam step.
    \EndFor
\EndFor
\State To generate at $(\gamma,\eps)$, draw $X_0\sim P$ and integrate the SDE with the learned drift \eqref{eq:induced}.
\end{algorithmic}
\end{algorithm}

\subsection{Teacher initialization and warm start}\label{subsec:warm}

We represent $P$ by source anchors $\{a_i\}_{i=1}^N$. The teacher maintains persistent chains indexed by anchor, $\gamma$, copy and temperature. We divide the log-temperature range into $R$ equal intervals. For each anchor, one uniform draw selects a common relative position within the intervals. We keep the resulting ladder fixed throughout training and share it across all values of $\gamma$ and copies (Appendix~\ref{app:implementation}). 
The temperature legs of one copy at a given $(a_i,\gamma_h)$ form a group. Within each group, we take conditional MALA steps \eqref{eq:mala} and periodically propose an exchange between adjacent temperatures by \eqref{eq:swap}. A warmer leg can thereby supply a cold leg with an endpoint from another basin.

We warm start the chains in the order $\gamma_1<\cdots<\gamma_H$. At $\gamma_1$, each chain starts near its anchor with a small step along $\nabla\ell(a_i)$ and a Gaussian perturbation at scale $\sqrt{\eps}$. After a block of MALA steps with swaps at $\gamma_h$, we use each chain's endpoint at $(a_i,\gamma_h,\eps)$ to initialize the corresponding chain at $(a_i,\gamma_{h+1},\eps)$ within the same copy. In this way a cold chain at $\gamma_{h+1}$ can start in a region already explored at $\gamma_h$. We keep a separate set of chains for each $\gamma_h$ and, once we reach $\gamma_H$, advance all sets for a further block of MALA steps with swaps before student training begins.

\subsection{Batch-wise teacher--student learning}\label{subsec:joint}

The student starts fitting after a finite warm-up while the teacher chains continue to mix, as in \cite{cheng2025worst}. Each epoch visits all groups once in random order. For each batch of whole groups, we advance its teacher chains by a block of MALA steps with temperature swaps. We draw a fresh bridge time and noise for each updated source--endpoint pair and take one Adam step using the weighted squared residual in \eqref{eq:student-loss}, averaged over pairs from all temperature legs in the current teacher batch. At the next visit, each chain resumes from its saved endpoint. The teacher evolves independently of the fitted drift throughout training. The teacher stores $\ell(Y)$ and $\nabla\ell(Y)$ with each endpoint, so after initialization only a new MALA proposal requires a loss and gradient evaluation. The student reuses the stored gradients when forming the bridge labels.

As the number of anchors or reward levels grows, the teacher groups can advance in parallel after warm-up, with swaps confined to each group and the batch size of the shared student held fixed.

\renewcommand{\topfraction}{.86}
\renewcommand{\textfraction}{.10}

\section{Experiments}\label{sec:exp}

We apply Algorithm~\ref{alg:m2a} to two synthetic examples and an image example in the latent space of a variational autoencoder (VAE). 
In each example, we fit one network across all reward strengths and temperature legs using the hybrid label \eqref{eq:hybrid}, uniform time weighting $\lambda(t)=1$ and parameter weight $c(\gamma,\eps)=1/\gamma$. 
 The ablation comparing labels and time weights on the two synthetic examples is given in  Section~\ref{subsec:labels-exp}.
More details on the experimental setup can be found in  Appendix~\ref{app:implementation}. 
The code is available at \url{https://github.com/xycheng/ent-flow-dro}.

\begin{table}[t]
\centering
{\small
\begin{tabular}{@{}lcccc@{}}
\toprule
$\gamma\backslash\epsilon$ & $1/64$ & $1/16$ & $1/4$ & $1/2$ \\
\midrule
$1/8$ & $0.0269 \pm 0.0037$ & $0.0401 \pm 0.0061$ & $0.0610 \pm 0.0054$ & $0.0798 \pm 0.0233$ \\
$1/4$ & $0.0270 \pm 0.0034$ & $0.0385 \pm 0.0036$ & $0.0603 \pm 0.0061$ & $0.0662 \pm 0.0107$ \\
$1/2$ & $0.0255 \pm 0.0035$ & $0.0349 \pm 0.0048$ & $0.0532 \pm 0.0082$ & $0.0728 \pm 0.0160$ \\
$1$ & $0.0426 \pm 0.0127$ & $0.0554 \pm 0.0128$ & $0.0758 \pm 0.0203$ & $0.0718 \pm 0.0180$ \\
\bottomrule
\end{tabular}
}
\caption{Two-dimensional example: $\SW(q_\theta, Q^*_{\rm ref})$. Here and in Tables~\ref{tab:16d} and~\ref{tab:labels}, 
each reported mean $\pm$ sample standard deviation is based on 25 scores from five independently trained models, 
each evaluated on the same five sets of random draws. 
The standard deviation reflects both training and evaluation variability.}
\label{tab:2d}
\end{table}

\begin{table}[t]
\centering
{\small
\begin{tabular}{@{}lcccc@{}}
\toprule
$\gamma\backslash\epsilon$ & $1/64$ & $1/16$ & $1/4$ & $1/2$ \\
\midrule
$1/8$ & $0.0292 \pm 0.0001$ & $0.0441 \pm 0.0012$ & $0.0648 \pm 0.0016$ & $0.0836 \pm 0.0020$ \\
$1/4$ & $0.0268 \pm 0.0004^{\dagger}$ & $0.0407 \pm 0.0008$ & $0.0632 \pm 0.0018$ & $0.0781 \pm 0.0017$ \\
$1/2$ & $0.0245 \pm 0.0006^{\dagger}$ & $0.0363 \pm 0.0008$ & $0.0548 \pm 0.0020$ & $0.0718 \pm 0.0047$ \\
$1$ & $0.0214 \pm 0.0011^{\dagger}$ & $0.0296 \pm 0.0015^{\dagger}$ & $0.0458 \pm 0.0021$ & $0.0589 \pm 0.0031$ \\
\bottomrule
\end{tabular}
}
\caption{Sixteen-dimensional example: $\SW(q_\theta, Q^*_{\rm ref})$ in $\R^{16}$, with the same averaging convention as in Table~\ref{tab:2d}. $^\dagger$: the evaluation reference is obtained by importance resampling instead of exact sampling (Appendix~\ref{app:exp-16d}); this does not affect the method.}
\label{tab:16d}
\end{table}

\paragraph{Evaluation metric}
In all three examples, we generate endpoints using 128 uniform Euler--Maruyama steps and denote the resulting terminal law at each parameter pair by $q_\theta$. 
In both synthetic examples, we evaluate the generator over a range of $\gamma$ and $\eps$.  The image example also tests held-out reward strengths. 
In the 2D and 16D examples, we estimate the sliced Wasserstein-2 distance $\SW(q_\theta, Q^*_{\rm ref})$ using samples from $q_\theta$ and the evaluation reference for $Q^*$. 
Each evaluation uses 512 generated and 512 reference samples.
See more in Appendix~\ref{app:evaluation}.

\subsection{Two-dimensional example}\label{subsec:2d}

The source distribution is Gaussian, and the loss favors motion to the right along a curved ridge. The loss is quadratic in the second coordinate given the first, so we can compute a numerical reference for the optimal endpoint law of the empirical source by integrating analytically in one coordinate and numerically in the other. Appendix~\ref{app:exp-2d} gives the loss, the training setup and the reference calculation.

\begin{figure}[t]
\centering
\includegraphics[width=.97\linewidth]{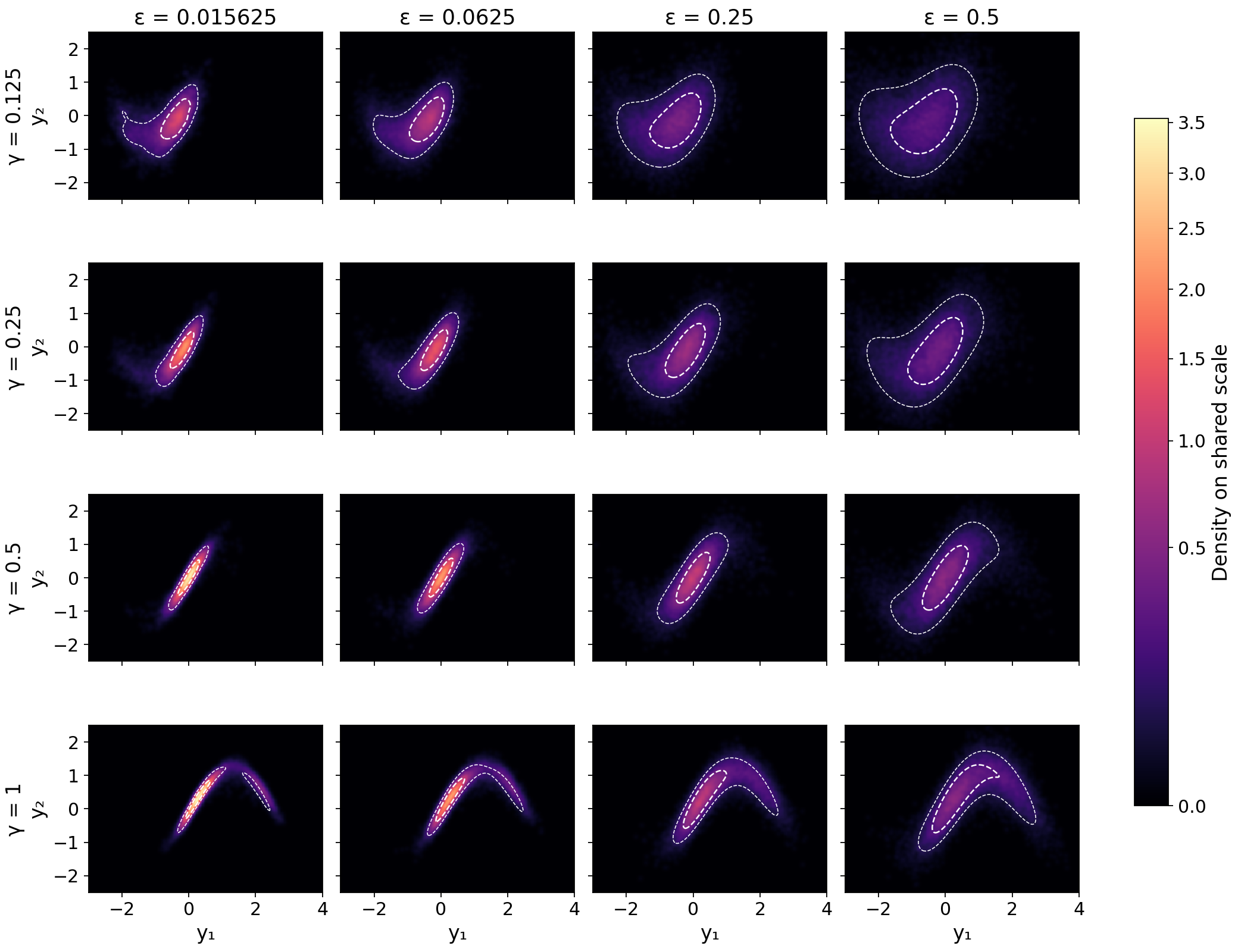}
\caption{Two-dimensional example. Densities of the generated samples (Gaussian KDE with bandwidth 0.05 on 20,000 samples per parameter pair), with the 50\% and 90\% highest-density contours of the reference (dashed). The student uses the hybrid label with uniform time weighting $\lambda(t)=1$.}
\label{fig:2d}
\end{figure}

Table \ref{tab:2d} reports the errors on a grid of $(\gamma,\eps)$, and Figure \ref{fig:2d} shows the generated densities with the reference contours. One network reproduces the curved high-density branch and its change across the grid: increasing $\gamma$ moves the mass further along the ridge, and increasing $\eps$ broadens the distribution. The errors generally increase with $\eps$, which partly reflects the larger spread of the distributions at the same sample size.

\begin{figure}[t]
\centering
\includegraphics[width=\linewidth]{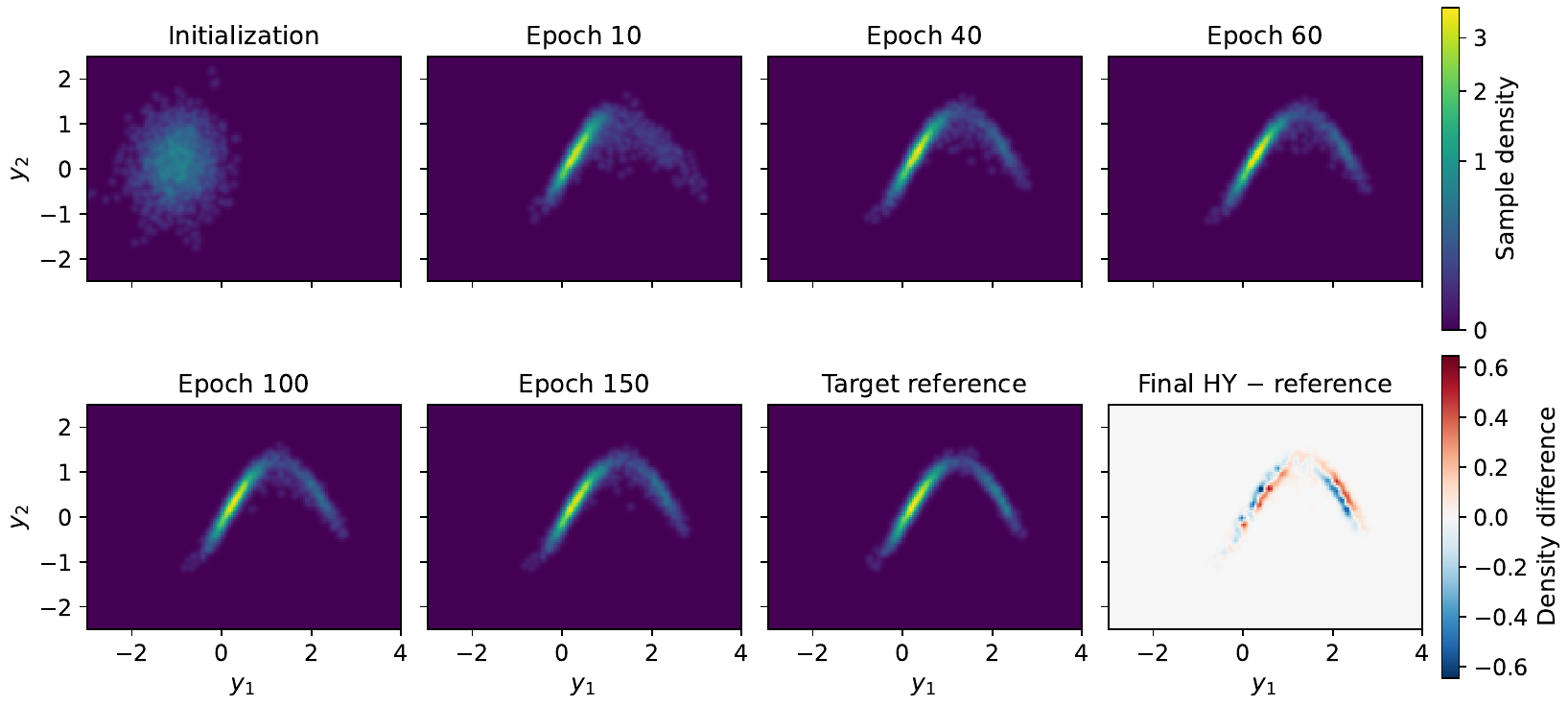}
\caption{Two-dimensional example, $(\gamma,\eps) = (1,1/64)$: generated sample densities at several epochs (2,560 samples each, common bins and smoothing), the reference density, and the final generated density minus the reference density. The student uses the hybrid label with $\lambda(t)=1$.}
\label{fig:evolution}
\end{figure}

Figure \ref{fig:evolution} shows the generated distribution at $(\gamma,\eps) = (1, 1/64)$, the largest reward and lowest temperature on the grid, at several epochs of joint training (in a single training run). 
The error $\SW$ decreases from $1.086$ at initialization to $0.129$ at epoch 10, $0.045$ at epoch 100 and $0.039$ at epoch 150. The generated samples develop the curvature of the target and concentrate around its branch, as the teacher chains
advance. The remaining differences are local deviations in width and mass along the narrow ridge.

\subsection{Sixteen-dimensional example}\label{subsec:16d}

The source distribution is Gaussian. The loss is the log density of a mixture of eight anisotropic Gaussians in a rotated coordinate system, so the conditional endpoint density in \eqref{eq:teacher} is proportional to a Gaussian times the $(\gamma/\eps)$-th power of the mixture. We sample the evaluation reference exactly at twelve of the sixteen parameter pairs and use importance resampling at the four pairs with $\gamma/\eps\ge16$. Appendix~\ref{app:exp-16d} gives the mixture and the reference construction.

Table \ref{tab:16d} reports the errors in the full sixteen-dimensional space. Figure~\ref{fig:16d} in Appendix~\ref{app:exp-16d} shows the generated densities in a fixed two-dimensional projection, where the generator reproduces the two mass regions and their change of concentration across the grid.

\subsection{Worst-case generation in latent image space}\label{subsec:fashion}
\begin{figure}[t]
\centering
\includegraphics[width=.875\linewidth]{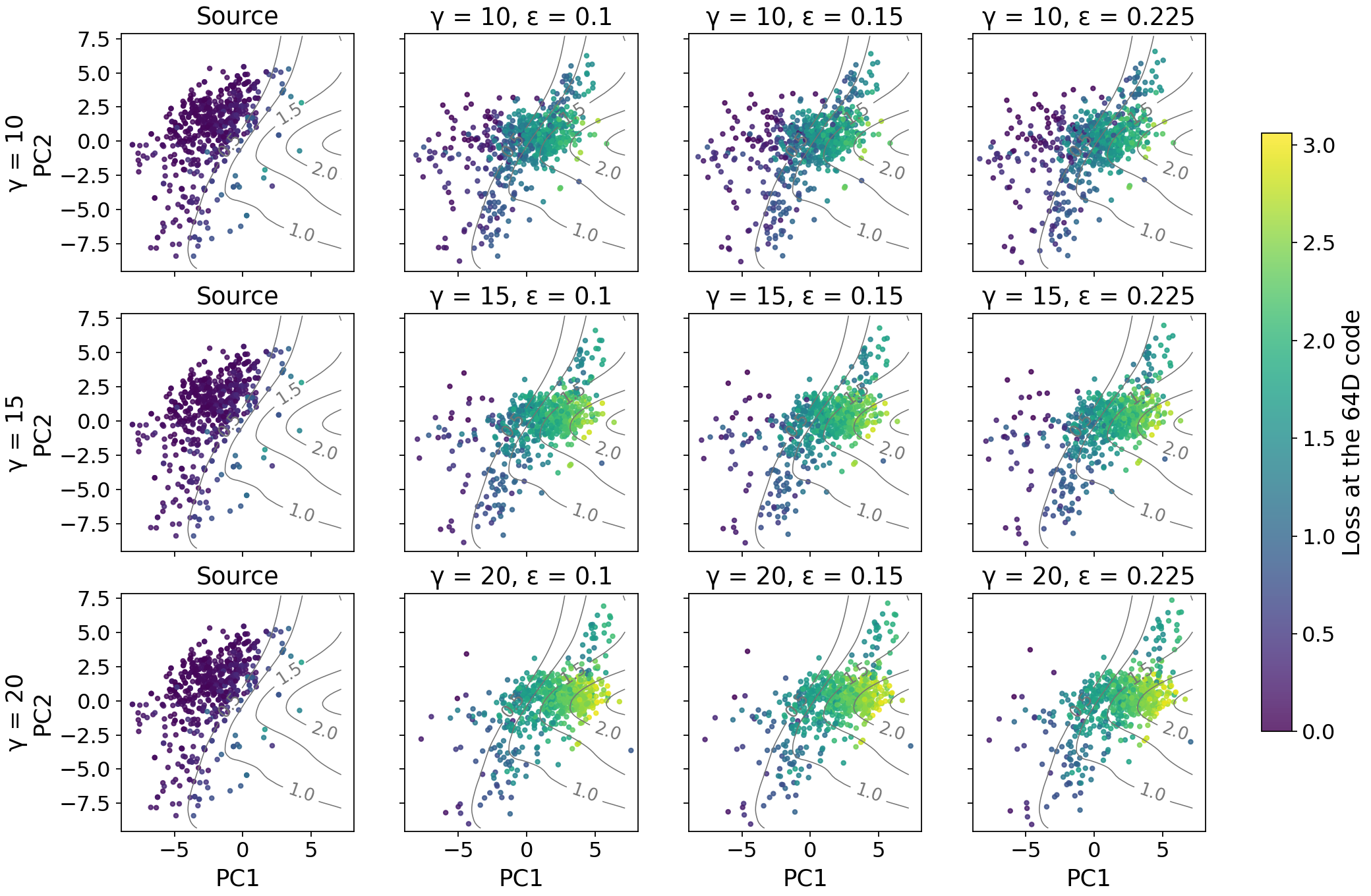}
\caption{Latent image example: 640 generated endpoints per parameter pair from 484 distinct held-out trousers in a principal-component projection fitted to real codes, colored by the loss at the 64-dimensional code. Gray contours are slices of the loss with the other components set to zero. The student uses the hybrid label with $\lambda(t)=1$.}
\label{fig:cloud}
\medskip

\includegraphics[width=.725\linewidth]{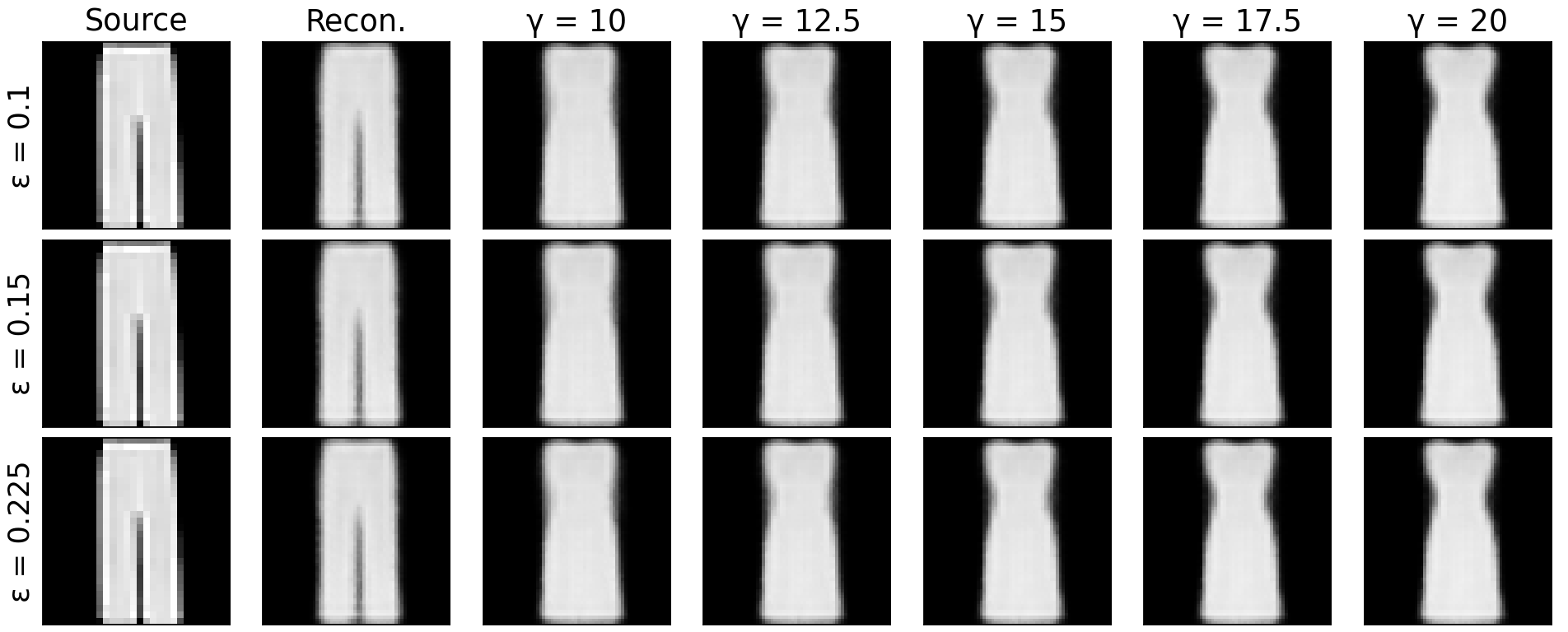}
\caption{Latent image example. Decoded worst-case samples from one held-out source. 
Columns vary $\gamma$ and rows vary $\eps$; $\gamma = 12.5, 17.5$ are not training values. Each panel shows the first of fifteen draws, using the same Brownian increments across the parameter grid. Samples use the fitted student from Figure~\ref{fig:cloud}.}
\label{fig:fashion-gamma}
\end{figure}

The source distribution consists of 64-dimensional latent codes of Fashion-MNIST trousers from a pretrained VAE. The loss increases as a frozen classifier assigns a higher probability to a decoded image being a dress. We train at $\gamma\in\{10,15,20\}$ and evaluate the loss, latent spread and decoded images on held-out sources. Appendix~\ref{app:exp-fashion} gives the loss and experimental setup.

Figure \ref{fig:cloud} shows 640 generated endpoints per parameter pair from 484 distinct held-out trousers, in a fixed principal-component projection. At $\eps = 0.15$, the mean loss of the generated codes is $1.248$, $1.669$ and $1.987$ for $\gamma = 10, 15, 20$, and at $\gamma=15$ the total variance of the 64-dimensional codes across the 640 generated endpoints is $47.99$, $51.34$ and $56.29$ for $\eps = 0.1, 0.15, 0.225$.
Figure \ref{fig:fashion-gamma} shows decoded images generated from one held-out source, chosen for its proximity to the classifier's decision boundary after reconstruction, across $(\gamma,\eps)$, including $\gamma = 12.5$ and $17.5$, which are not training values. At $\eps=0.1$ and $0.15$, both held-out reward strengths interpolate throughout the trajectory in the reduced coordinates of Section~\ref{subsec:reduction}. At $\eps=0.225$, the initial part of the trajectory lies outside the training region in reduced coordinates for both $\gamma=12.5$ and $\gamma=17.5$. The generated images show the same qualitative trend as elsewhere on the grid. At each temperature, the generated images from this source have a dress-like silhouette even at $\gamma=10$, and the waist becomes more pronounced as $\gamma$ increases. Figures~\ref{fig:fashion-draws} and~\ref{fig:fashion-second-source} in Appendix~\ref{app:exp-fashion} show the variation across fifteen draws from this source at fixed $\gamma$, and a second trouser source whose generated images have short sleeves across the parameter grid.

\begin{table}[t]
\centering\small
\setlength{\tabcolsep}{4pt}
\begin{tabular}{@{}llcccc@{}}
\toprule
& & \multicolumn{2}{c}{2D} & \multicolumn{2}{c}{16D} \\
\cmidrule(lr){3-4}\cmidrule(l){5-6}
Label & $\lambda(t)$ & Endpoint $\SW$ & Drift MSE & Endpoint $\SW$ & Drift MSE \\
\midrule
DB & $1-t$ & $0.0529 \pm 0.0021$ & $0.0340 \pm 0.0114$ & $0.0500 \pm 0.0005$ & $0.1309 \pm 0.0114$ \\
TG & $1$ & $0.0531 \pm 0.0034$ & $0.0122 \pm 0.0059$ & $0.0488 \pm 0.0004$ & $0.0492 \pm 0.0064$ \\
TI & $1$ & $0.0519 \pm 0.0025$ & $0.0103 \pm 0.0058$ & $0.0488 \pm 0.0005$ & $0.0477 \pm 0.0044$ \\
HY & $1-t$ & $0.0522 \pm 0.0024$ & $0.0348 \pm 0.0107$ & $0.0486 \pm 0.0005$ & $0.0706 \pm 0.0089$ \\
HY & $1$ & $0.0520 \pm 0.0024$ & $0.0091 \pm 0.0042$ & $0.0484 \pm 0.0005$ & $0.0352 \pm 0.0048$ \\
HY & $1/(2\sqrt{1-t})$ & $0.0530 \pm 0.0023$ & $0.0037 \pm 0.0011$ & $0.0483 \pm 0.0005$ & $0.0210 \pm 0.0033$ \\
\midrule
\multicolumn{2}{l}{Reference to reference} & $0.0505$ & --- & $0.0483$ & --- \\
\bottomrule
\end{tabular}
\caption{Terminal marginal and late-time drift errors for six label--weight pairs. The drift MSE is computed at $t=0.99$ in the original coordinates. For each fit and evaluation, we first average each error with equal weight over the 16 parameter pairs. For each configuration, we report the mean $\pm$ sample standard deviation of the resulting 25 grid averages (five independent fits, five paired evaluations per fit). The last row gives the mean $\SW$ between two reference samples drawn independently at the same anchors, averaged over the grid and the five evaluations.}
\label{tab:labels}
\end{table}

\subsection{Effect of bridge label and time weight}\label{subsec:labels-exp}

Table~\ref{tab:labels} compares TG, TI and HY at $\lambda=1$, DB and HY at $\lambda=1-t$, and HY across all three time weights in Table~\ref{tab:labels-config}. Within each example, the students share the teacher trajectory, initial network parameters and training budget. 
We report the terminal marginal error $\SW(q_\theta,Q^*_{\rm ref})$ and the mean squared error of the fitted drift relative to the reference drift at \(t=0.99\).
All six admissible label--weight pairs give mean terminal $\SW$ values close to the reference-to-reference distances in the last row of Table~\ref{tab:labels}. At $\lambda=1$, HY has lower mean drift MSE at $t=0.99$ than TG and TI in both examples. 
For HY, the mean drift MSE at $t=0.99$ decreases across the three schedules $1-t$, $1$, and $1/(2\sqrt{1-t})$ in both examples. All three weights reproduce the curved ridge at both temperatures shown in Figure~\ref{fig:2d-hy-weights}.

\section{Discussion}\label{sec:discuss}

Our bridge-matching approach to the inner DRO problem can be extended in several directions.
First, samples from the learned SDE could be used to distill a one-step conditional generator.
Given a source point and a parameter pair $(\gamma,\eps)$, the model would learn to map Gaussian noise directly to an endpoint. At a new source point, fresh noise draws would then give samples from the fitted conditional endpoint law in one network evaluation per draw.
One candidate is a conditional mean flow~\cite{arruda2026conditional}, which extends the one-step flow model \cite{geng2025mean}. 
Second, one can replace the transport penalty in the inner problem with a debiased Sinkhorn divergence~\cite{feydy2019interpolating}. This would introduce the self-transport cost of the unknown terminal law $Q$. One possible way to account for this term is to extend the iterative scheme of Section~\ref{sec:iterative-bm}.

Finally,
the solver developed here for a fixed loss could serve as the inner step of an algorithm for the full minimax DRO problem. Following the single-loop scheme of \cite{cheng2025worst}, one could alternate updates of the decision variable, conditional MCMC steps for the teacher, and bridge matching for the student.
Each update of the decision variable changes the target coupling. A convergence analysis would therefore need to control how closely the teacher tracks the evolving optimal coupling and how accurately the student matches the teacher.

\section*{Acknowledgement}

XC was supported by NSF DMS-2237842. 
YX was partially supported by NSF CMMI-2112533 and the Coca-Cola Foundation.

\paragraph*{Declaration of AI Use}
The authors used GPT-6 Astra to assist with theoretical development, proof drafting, and manuscript revision. 
They used OpenAI Codex to help write the code and analyze the numerical results. 
The authors checked the theory and proofs, 
verified the experimental results, 
and wrote the final manuscript. 
They take responsibility for its contents.

\bibliographystyle{plain}
\bibliography{refs}

\appendix
\setcounter{table}{0}
\setcounter{figure}{0}
\renewcommand{\thetable}{A.\arabic{table}}
\renewcommand{\thefigure}{A.\arabic{figure}}

\section{Proofs}\label{app:proofs}

\subsection{Proofs for Section~\ref{sec:fixed}}\label{app:proofs-fixed}

\begin{proof}[Proof of Proposition~\ref{prop:gibbs}]
The Gibbs variational principle \cite[Prop.~1.4.2]{dupuis1997weak} applies at each source point and gives \eqref{eq:coupling}. 
The Brownian-bridge representation in \eqref{eq:lift} follows from the static--dynamic correspondence for the Schr\"odinger problem \cite[Sec.~2]{leonard2014survey}.
To see this directly, note that given $X_0=a$, the Gibbs tilt of Brownian motion by $g(X_1)$ has normalizer $h_0(a)$. Integrating with respect to $P(da)$ gives \eqref{eq:coupling} and \eqref{eq:lift}, since the tilt preserves the conditional bridges. The conditional minimum is $-\eps\log h_0(a)$, giving the path value $-\eps\E_P\log h_0(A)$. Among path laws with marginals $P$ and $Q^*$ the expected reward is constant, so $\Dstar$ minimizes $\KL(\cdot\,\|\,R^P)$ over these laws. The value shift comes from the Gaussian normalizer,
$-\eps\log G_\eps(y-a)=\tfrac12\|y-a\|^2+\tfrac{d\eps}{2}\log(2\pi\eps)$.
\end{proof}

\begin{proof}[Proof of Proposition~\ref{prop:optimal-drift}]
For each admissible $u$, condition on $X_0=a$. Since $u$ is a feedback drift, $u(t,X_t)/\sqrt{\eps}$ is the drift of $(X_t-a)/\sqrt{\eps}$ in its natural filtration.
Proposition~1 of \cite{lehec2013entropy} gives finite entropy for $P$-almost every $a$, and Theorem~2 there identifies it with half the expected energy of this drift. Averaging over the common initial law $P$ gives the Brownian entropy--energy identity
\[
\eps\KL(\mathbb P^u\,\|\,R^P)=\frac12\E^u\int_0^1\|u(t,X_t)\|^2\,dt.
\]
Thus \eqref{eq:control} restricts \eqref{eq:path} to controlled laws. 
The path minimum is therefore a lower bound on the cost of every admissible control. To prove equality, it suffices to exhibit a feedback drift attaining this bound.

For Brownian motion with covariance rate $\eps I_d$ and terminal cost $-F$, the feedback formula \cite[Ch.~VI, Thm.~4.1]{fleming2006controlled} gives \eqref{eq:drift} and the minimum cost $-\eps\log h_0(a)$ from $X_0=a$. Integrating with respect to $P(da)$ gives the path minimum in Proposition~\ref{prop:gibbs}. Its unique minimizer is $\Dstar$, so $\mathbb P^{u^*}=\Dstar$.

Averaging $\eps\nabla g=g\nabla F$ in \eqref{eq:h} gives $\eps\|\nabla h_t\|\le\|\nabla F\|_\infty h_t$. Since $h_t\ge\inf g>0$ and its first two derivatives are uniformly bounded, $\nabla^2\log h_t$ is uniformly bounded as well.
\end{proof}

\begin{proof}[Proof of Theorem~\ref{thm:recovery}]
Since $R^P$ is Markov and the density in \eqref{eq:lift} factors as $h_0(X_0)^{-1}g(X_1)$, Theorem~2.14 of \cite{leonard2014reciprocal} implies that $\Dstar$ is Markov. The Doob $h$-transform formula \cite[Sec.~7.5, Eq.~(7.74)]{sarkka2019applied} gives the transition density $G_{\eps(t-s)}(y-x)h_t(y)/h_s(x)$ from $(s,x)$ to $(t,y)$. Taking the later time to be $1$ and using $h_1=g$ gives \eqref{eq:future}.
\end{proof}

\subsubsection{Population matching and label variance}\label{app:labels}

\begin{proof}[Proof of Proposition~\ref{prop:bridge-labels}]
By the bridge mixture in \eqref{eq:lift}, $(B_t,Y)$ has the law of $(X_t,X_1)$ under $\Dstar$, so \eqref{eq:future} gives the conditional density of $Y$ given $B_t=x$. Differentiating the Gaussian kernel in \eqref{eq:h} gives $\eps\nabla\log h_t(x)=\E[(Y-x)/(1-t)\mid B_t=x]$. 
Moving the derivative onto $g$ by integration by parts and using $\eps\nabla g=g\nabla F$ gives $\eps\nabla\log h_t(x)=\E[\nabla F(Y)\mid B_t=x]$.
The common value is $u^*(t,x)$ by \eqref{eq:drift}.
\end{proof}

\begin{proof}[Proof of Proposition~\ref{prop:population-bridge-matching}]
Conditional Jensen gives $v(t,B_t)$ a finite weighted second moment. Expand $u-L_t^\beta=(u-v)+(v-L_t^\beta)$ at $(t,B_t)$. The cross term has conditional expectation zero given $B_t$. Multiplying by $\lambda(t)$ and integrating proves \eqref{eq:population-matching-excess}. At $\pi^*$, boundedness of $F$ gives uniform upper and positive lower bounds on $g$, so the conditional density in \eqref{eq:future} is bounded by $C G_{\eps(1-t)}(y-x)$ uniformly in $t,x$. Hence $\E\|L_t^{\rm D}\|^2\le C d\eps/(1-t)$. Since $L_t^{\rm G}$ is bounded, \eqref{eq:admissible} gives the finite weighted second moment of $L_t^\beta$. By \eqref{eq:labels}, the two component labels have conditional mean $u^*$, so their mixture in \eqref{eq:Lbeta} does as well. The law of $B_t$ is then $\Dstar_t$, which gives \eqref{eq:excess}.
\end{proof}

\begin{proof}[Proof of Lemma~\ref{prop:variance}]
Set $s=\eps(1-t)$ and condition on $B_t=x$. By \eqref{eq:future}, $Y$ has density $G_s(y-x)g(y)/h_t(x)$. Differentiating this Gaussian convolution twice in $x$ gives
\[
\Cov(Y\mid B_t=x)=s I_d+s^2\nabla^2\log h_t(x).
\]
The Hessian is uniformly bounded since $h_t$ is bounded below and its first two derivatives are bounded. Taking the trace and dividing by $(1-t)^2$ proves the displacement expansion.

For the gradient label, write $\nabla F(x+h)=\nabla F(x)+\nabla^2 F(x)h+R_x(h)$. At fixed $x$, differentiability gives $R_x(h)=o(\|h\|)$, and boundedness of the Hessian gives $\|R_x(h)\|\le 2\|\nabla^2 F\|_\infty\|h\|$. Given $B_t=x$, the density of $(Y-x)/\sqrt{s}$ is bounded by $C G_1(z)$ uniformly in $s$. Thus $R_x(\sqrt{s}\,z)/\sqrt{s}\to0$ pointwise, and its squared norm is bounded by $4\|\nabla^2 F\|_\infty^2\|z\|^2$. Dominated convergence gives $\E[\|R_x(Y-x)\|^2\mid B_t=x]=o(s)$. The covariance formula above gives the linear term a variance trace of $s\|\nabla^2F(x)\|_F^2+O(s^2)$. Its cross term with $R_x(Y-x)$ is $o(s)$ by Cauchy--Schwarz. Substituting $s=\eps(1-t)$ yields the second expansion.
\end{proof}

\begin{proof}[Proof of Lemma~\ref{lem:hybrid-variance-bound}]
Since $g=e^{\gamma\ell/\eps}$ and $\ell$ is bounded, $\sup g/\inf g=\exp\!\big(\gamma(\sup\ell-\inf\ell)/\eps\big)<\infty$. By \eqref{eq:future}, the density of $Y$ given $B_t=x$ is bounded by $(\sup g/\inf g)G_{\eps(1-t)}(y-x)$, so $\E[\|Y-x\|^2\mid B_t=x]\le d\,(\sup g/\inf g)\,\eps(1-t)$.
Given $B_t=x$, the label in \eqref{eq:Lbeta} is $f_{t,x}(Y)$, where $f_{t,x}(y)=(1-\beta_t)\nabla F(y)+\beta_t(y-x)/(1-t)$. Its Lipschitz constant is at most $(1-\beta_t)L_F+\beta_t/(1-t)$. Hence
\[
\operatorname{tr}\Cov(L_t^\beta\mid B_t=x)
\le \E[\|f_{t,x}(Y)-f_{t,x}(x)\|^2\mid B_t=x]
\le \left((1-\beta_t)L_F+\frac{\beta_t}{1-t}\right)^2\E[\|Y-x\|^2\mid B_t=x].
\]
The preceding second-moment bound gives the claim with $C=d\eps\,\sup g/\inf g$.
\end{proof}

\begin{lemma}[Comparison of label variances]\label{lem:label-variance-comparison}
Let $\nabla F$ be $L_F$-Lipschitz. For any endpoint coupling, fix $0<t<1$ and a state $x$ at which the conditional law of $Y$ given $B_t=x$ has finite second moment. The conditional variance traces of the labels in \eqref{eq:bridge} and \eqref{eq:label-LG} satisfy
\[
V_{\rm G}(t,x)\le L_F^2(1-t)^2 V_{\rm D}(t,x).
\]
\end{lemma}

\begin{proof}[Proof of Lemma~\ref{lem:label-variance-comparison}]
Take independent draws $Y,Y'$ from this conditional law. The variance trace is half the expected squared difference of two independent copies, so
\[
V_{\rm G}(t,x)=\tfrac12\E\|\nabla F(Y)-\nabla F(Y')\|^2
\le \tfrac12 L_F^2\E\|Y-Y'\|^2
= L_F^2(1-t)^2 V_{\rm D}(t,x).
\]
\end{proof}

\begin{lemma}[Exact cancellation for a quadratic loss]\label{lem:hybrid-quadratic}
Let $\ell(y)=c^\top y-\kappa\|y\|^2/2$ with $c\in\R^d$ and $\kappa\ge0$. For $0<t<1$, take $\beta_t=\kappa\gamma(1-t)/(1+\kappa\gamma(1-t))$ in \eqref{eq:Lbeta}. Then
\[
L_t^\beta=\frac{\gamma(c-\kappa B_t)}{1+\kappa\gamma(1-t)}.
\]
Thus $L_t^\beta$ has zero conditional variance given $B_t$. For $\kappa=1$, this choice gives the default hybrid label \eqref{eq:hybrid}.
\end{lemma}

\begin{proof}[Proof of Lemma~\ref{lem:hybrid-quadratic}]
Substituting $L_t^{\rm G}=\gamma(c-\kappa Y)$ and $(1-t)L_t^{\rm D}=Y-B_t$ into \eqref{eq:Lbeta} gives the numerator $\gamma(c-\kappa Y)+\kappa\gamma(Y-B_t)=\gamma(c-\kappa B_t)$.
\end{proof}

The choice $\kappa=1$ corresponds to unit curvature on the scale of $\ell$, so rescaling the loss changes the curvature used to choose the coefficient.

\subsubsection{Student error}\label{app:student-error}

\begin{proof}[Proof of Theorem \ref{thm:kl}]
We first note that under $\Dstar$, $X_t = X_0 + \int_0^t u^*(s,X_s)ds + \sqrt{\eps}W^*_t$ for a Brownian motion $W^*$ (Proposition~\ref{prop:optimal-drift}), and since $\|u^*\|_\infty \le \gamma\|\nabla\ell\|_\infty$,
\begin{equation}\label{eq:second-moment}
m_2 := \sup_{t\in[0,1]} \E_{\Dstar}\|X_t\|^2 \le 3\big(\E_P\|A\|^2 + \gamma^2\|\nabla\ell\|_\infty^2 + \eps d\big) < \infty.
\end{equation}
Let $\zeta_t = (u(t,X_t) - u^*(t,X_t))/\sqrt{\eps}$. By the linear growth of $u$ and the boundedness of $u^*$, $\|\zeta_t\| \le C(1+\|X_t\|)$ for a constant $C$. Let $\mathcal Z_t = \exp\{\int_0^t \zeta_s\cdot dW^*_s - \frac12\int_0^t\|\zeta_s\|^2ds\}$. Conditionally on $X_0 = a$, the bound $\|\zeta_t\| \le C(1 + \|a\| + \sqrt{\eps}\sup_{s\le t}\|W^*_s\| + t\|u^*\|_\infty)$ is of linear growth in the Brownian path, so by Bene\v{s}' condition \cite[Corollary 3.5.16]{karatzas1991brownian}, $\E_{\Dstar}[\mathcal Z_1 \mid X_0 = a] = 1$ for every $a$, and integrating with respect to $P(da)$ shows that $\mathcal Z$ is a martingale on $[0,1]$ under $\Dstar$; no exponential moment of $P$ is needed. Define $\tilde{\mathbb P} = \mathcal Z_1 \Dstar$. By Girsanov's theorem, $\tilde W_t = W^*_t - \int_0^t \zeta_s ds$ is a Brownian motion under $\tilde{\mathbb P}$, and $dX_t = u(t,X_t)dt + \sqrt{\eps}d\tilde W_t$. Since $\E_{\Dstar}[\mathcal Z_1 \mid X_0] = 1$, the law of $X_0$ under $\tilde{\mathbb P}$ is still $P$. By uniqueness in law (Assumption \ref{assump:drift}), $\tilde{\mathbb P} = \mathbb P^u$. Since $\mathcal Z_1 > 0$, $\Dstar \ll \mathbb P^u$ with $d\Dstar/d\mathbb P^u = 1/\mathcal Z_1$, and
\[
\KL(\Dstar \,\|\, \mathbb P^u) = \E_{\Dstar}[-\log \mathcal Z_1]
= \E_{\Dstar}\Big[ -\int_0^1 \zeta_t\cdot dW^*_t + \frac12\int_0^1\|\zeta_t\|^2dt \Big]
= \frac{1}{2\eps}\int_0^1 \E_{\Dstar}\|u(t,X_t) - u^*(t,X_t)\|^2 dt,
\]
where the stochastic integral has mean zero because $\E_{\Dstar}\int_0^1\|\zeta_t\|^2 dt \le 2C^2(1+m_2) < \infty$. The integral on the right is $\delta_*(u)$, proving \eqref{eq:kl-identity}. For every admissible $(\beta,1)$, Proposition~\ref{prop:population-bridge-matching} gives a finite second moment for the label under the uniform time weight. Together with the linear growth of $u$ and \eqref{eq:second-moment}, this gives $\calL_{\beta,1}(u)<\infty$ as required in \eqref{eq:excess}.

The coupling $\pi^u$ and the marginal $Q^u$ are the images of $\mathbb P^u$ under $X \mapsto (X_0,X_1)$ and $X \mapsto X_1$, and the same holds for $\pi^*$, $Q^*$ and $\Dstar$. The data processing inequality for the KL divergence gives the first part of \eqref{eq:kl-bound}, and Pinsker's inequality ${\rm TV} \le \sqrt{\KL/2}$, together with the data processing inequality for TV, gives the second part.
\end{proof}

\begin{proof}[Proof of Theorem \ref{thm:w2}]
Since $u$ is Lipschitz in $x$ by hypothesis and $u^*$ by Proposition~\ref{prop:optimal-drift}, both SDEs have unique strong solutions. Let $X$ and $\hat X$ be the solutions with drifts $u^*$ and $u$, driven by the same $X_0 \sim P$ and the same Brownian motion; then $(X_0,X_1) \sim \pi^*$ and $(X_0,\hat X_1) \sim \pi^u$. With $\Delta u := u - u^*$,
\[
\|\hat X_t - X_t\| \le \int_0^t \big( \|u(s,\hat X_s) - u(s,X_s)\| + \|\Delta u(s,X_s)\| \big) ds \le \int_0^t \big( L_u\|\hat X_s - X_s\| + \|\Delta u(s,X_s)\| \big)ds,
\]
and Gronwall's inequality gives $\|\hat X_1 - X_1\| \le \int_0^1 e^{L_u(1-t)}\|\Delta u(t,X_t)\|dt$. Let $\varrho(t) = (\E_{\Dstar}\|\Delta u(t,X_t)\|^2)^{1/2}$. By Minkowski's inequality and Cauchy--Schwarz,
\begin{equation}\label{eq:proof-w2-1}
\W(\pi^u,\pi^*) \le \big(\E\|\hat X_1 - X_1\|^2\big)^{1/2} \le \int_0^1 e^{L_u(1-t)} \varrho(t)\,dt
\le \Big(\int_0^1 e^{2L_u(1-t)}dt\Big)^{1/2}\Big(\int_0^1 \varrho(t)^2dt\Big)^{1/2}.
\end{equation}
The first factor is $c(L_u)$ and the second is $\sqrt{\delta_*(u)}\le\sqrt{\delta}$. Finally, $\W(Q^u,Q^*) \le \W(\pi^u,\pi^*)$ since the projection to the second coordinate is 1-Lipschitz.
\end{proof}

\subsubsection{Error bounds with the time weight $1-t$}\label{app:critical}

In this section, we consider the matching loss $\calL_{\beta,1-t}$ with the time weight $\lambda(t) = 1-t$, for which every $\beta$ is admissible, including the displacement label. As in \eqref{eq:excess}, the excess loss is
\[
\delta := \calL_{\beta,1-t}(u) - \calL_{\beta,1-t}(u^*) = \int_0^1 (1-t)\, \varrho(t)^2 dt, 
\qquad \varrho(t) = \big(\E_{\Dstar}\|u(t,X_t) - u^*(t,X_t)\|^2\big)^{1/2}.
\]
For a fixed $(\gamma,\eps)$, the inner term of the pooled loss \eqref{eq:student-loss} with $\lambda(t) = 1-t$ has the excess $c(\gamma,\eps)\,\delta$, by the argument in the proof of Corollary \ref{cor:pooled}. The weight $1-t$ is critical: the following example shows that a small $\delta$ alone does not control the generated distribution.

\begin{example}\label{ex:critical}
Let $d=1$ and $\ell \equiv 0$, so that $u^*=0$. For $n\ge 1$, take the continuous drift $u_n(t,x)=1/\bigl((n+1)\max\{1-t,e^{-n}\}\bigr)$. Splitting the integrals at $t=1-e^{-n}$ gives
\[
\delta_n=\int_0^1(1-t)\,u_n(t,x)^2\,dt=\frac{n+1/2}{(n+1)^2}\to 0,
\qquad
\int_0^1 u_n(t,x)\,dt=1.
\]
Since $u_n$ is independent of $x$, $Q^{u_n}$ is $Q^*$ shifted by one, and $\W(Q^{u_n},Q^*)=1$ for every $n$.
\end{example}

The example suggests to control the drift error near $t=1$ by
\[
M := \sup_{t\in[0,1]} \varrho(t).
\]
The following lemma shows that $M$ is finite for any drift satisfying Assumption \ref{assump:drift}.

\begin{lemma}\label{lemma:M-finite}
Under Assumptions \ref{assump:loss} and \ref{assump:drift}, $M \le C_u(1 + m_2^{1/2}) + \gamma\|\nabla\ell\|_\infty < \infty$, where $m_2$ is as in \eqref{eq:second-moment}.
\end{lemma}

\begin{proof}[Proof of Lemma~\ref{lemma:M-finite}]
By the triangle inequality in $L^2(\Dstar_t)$, $\varrho(t) \le (\E_{\Dstar}\|u(t,X_t)\|^2)^{1/2} + \|u^*\|_\infty \le C_u(1 + (\E_{\Dstar}\|X_t\|^2)^{1/2}) + \gamma\|\nabla\ell\|_\infty$, and $\E_{\Dstar}\|X_t\|^2 \le m_2$.
\end{proof}

\begin{proposition}[KL bound with the weight $1-t$]\label{prop:kl-critical}
Under Assumptions \ref{assump:loss} and \ref{assump:drift}, for any $s \in (0,1]$,
\[
\KL(\Dstar\,\|\,\mathbb P^u) \le \frac{1}{2\eps}\Big( \frac{\delta}{s} + M^2 s\Big).
\]
In particular, $\KL(\pi^*\,\|\,\pi^u) \le \KL(\Dstar\,\|\,\mathbb P^u) \le M\sqrt{\delta}/\eps$.
\end{proposition}

\begin{proof}[Proof of Proposition~\ref{prop:kl-critical}]
By Theorem \ref{thm:kl}, $2\eps\KL(\Dstar\,\|\,\mathbb P^u) = \int_0^1 \varrho(t)^2dt$. On $[0,1-s]$, $\varrho(t)^2 \le (1-t)\varrho(t)^2/s$, which integrates to at most $\delta/s$; on $[1-s,1]$, $\varrho(t)^2 \le M^2$. Since $\varrho(t)\le M$, we have $\delta\le M^2\int_0^1(1-t)\,dt=M^2/2$. If $\delta=0$, then $\varrho(t)=0$ almost everywhere and the path KL is zero. Otherwise $s=\sqrt{\delta}/M$ belongs to $(0,1]$ and gives the second statement.
\end{proof}

The $\sqrt{\delta}$ rate for the path KL bound cannot be improved using only $\delta$ and $M$: if $\varrho(t) = M\mathbf 1_{\{t > 1-s\}}$, then $\delta = M^2s^2/2$ and $\int_0^1 \varrho(t)^2 dt = M^2 s = M\sqrt{2\delta}$.

\begin{proposition}[Wasserstein bound with the weight $1-t$]\label{prop:w2-critical}
Under the regularity assumptions of Theorem \ref{thm:w2}, for any $s \in (0,1]$,
\[
\W(\pi^u,\pi^*) \le e^{L_u}\Big(\sqrt{\delta\log(1/s)} + Ms\Big).
\]
In particular, if $\delta>0$, then $\W(Q^u,Q^*) \le \W(\pi^u,\pi^*) \le e^{L_u}\sqrt{\delta}\big(1 + \sqrt{\log(M/\sqrt{\delta})}\big)$.
\end{proposition}

\begin{proof}[Proof of Proposition~\ref{prop:w2-critical}]
Start from the middle expression in \eqref{eq:proof-w2-1} and split the integral at $1-s$. On $[0,1-s]$, by Cauchy--Schwarz,
\[
\int_0^{1-s} e^{L_u(1-t)}\varrho(t)dt \le e^{L_u}\Big(\int_0^{1-s}\frac{dt}{1-t}\Big)^{1/2}\Big(\int_0^1(1-t)\varrho(t)^2dt\Big)^{1/2} = e^{L_u}\sqrt{\log(1/s)\,\delta}.
\]
On $[1-s,1]$, $\varrho(t)\le M$ gives the bound $e^{L_u}Ms$. The choice $s = \sqrt{\delta}/M$ gives the second statement.
\end{proof}

For a single drift $u$ satisfying Assumption \ref{assump:drift}, $M < \infty$ by Lemma \ref{lemma:M-finite}. For a sequence $u_n$ with weighted errors $\delta_n \to 0$, the KL bound tends to zero provided $M_n\sqrt{\delta_n} \to 0$, in particular if $\sup_n M_n < \infty$; by Lemma \ref{lemma:M-finite}, this holds if the linear growth constants $C_{u_n}$ are bounded, for example for networks with clipped outputs or uniformly bounded Lipschitz constants and $\sup_{n,t}\|u_n(t,0)\| < \infty$. The Wasserstein bound tends to zero if, in addition, $\sup_n L_{u_n} < \infty$. Compared with the weight $1$, the Wasserstein bound loses only the factor $\sqrt{\log(M/\sqrt{\delta})}$,
while the KL bound changes from $O(\delta)$ to $O(\sqrt{\delta})$ when $M$ is uniformly bounded.

In Example~\ref{ex:critical}, $L_{u_n}=0$ but $M_n=e^n/(n+1)\to\infty$. Since $\delta_n\sim 1/n$ and $\log(M_n/\sqrt{\delta_n})\sim n$, the Wasserstein bound tends to one, the exact terminal error. Thus even for spatially constant drifts, a vanishing weighted error alone does not imply convergence in $\W$ of the terminal laws.

\subsubsection{Teacher error}\label{app:teacher}

\begin{proof}[Proof of Proposition~\ref{prop:teacher}]
Write $u_t=u(t,B_t)$ and $u_t^*=u^*(t,B_t)$. For each $0<t<1$, compare the two squared losses before integrating over time,
\[
D_t=\|u_t-L_t^\beta\|^2-\|u_t^*-L_t^\beta\|^2
   =\langle u_t-u_t^*,u_t+u_t^*-2L_t^\beta\rangle .
\]
The conditional expectation of the label at $B_t$ is $u_t^*$ under $\pi^*$ and $u_\pi(t,B_t)$ under $\pi$. Expanding the two squares about these conditional means gives
\[
\E_{\pi^*}D_t=\E_{\pi^*}\|u_t-u_t^*\|^2,\qquad
\E_\pi D_t=\E_\pi\!\left[\|u_t-u_\pi(t,B_t)\|^2-\|u_t^*-u_\pi(t,B_t)\|^2\right].
\]
Let $\Phi(a,y)=\int_0^1\E[D_t\mid A=a,Y=y]\,dt$. The conditional expectation uses the same Gaussian bridge \eqref{eq:bridge} under either coupling. To justify integration for unbounded labels, observe that, given $(a,y)$,
\[
L_t^{\rm D}=y-a-\sqrt{\frac{\eps t}{1-t}}\,Z,\qquad L_t^{\rm G}=\nabla F(y).
\]
By Proposition~\ref{prop:optimal-drift}, $\|u^*\|_\infty\le K_u$, so $|D_t|\le4K_u(K_u+\|L_t^\beta\|)$. Since $\beta_t\in[0,1]$, $\E\|Z\|\le\sqrt d$ and $\int_0^1(1-t)^{-1/2}dt=2$, we obtain
\[
|\Phi(a,y)|\le\int_0^1\E[|D_t|\mid A=a,Y=y]\,dt
\le 4K_u\bigl(2K_u+\|y-a\|+2\sqrt{d\eps}\bigr).
\]
The optimal coupling has finite second moments by \eqref{eq:second-moment}. The preceding estimate gives absolute integrability of $D_t$ over time under both couplings. Integrating the conditional-mean identities therefore gives
\[
\delta_*(u)\le\delta_\pi(u)+\int\Phi\,d(\pi^*-\pi).
\]
The variation measure $|\pi^*-\pi|$ has mass $2\,{\rm TV}(\pi,\pi^*)$ and is dominated by $\pi+\pi^*$. By Cauchy--Schwarz,
\[
\left|\int\Phi\,d(\pi^*-\pi)\right|
 \le \sqrt{2\,{\rm TV}(\pi,\pi^*)}\,
       \bigl(\E_\pi\Phi^2+\E_{\pi^*}\Phi^2\bigr)^{1/2}.
\]
The bound on $\Phi$ gives the stated dependence of $C$, uniformly in $\beta$. Equation~\eqref{eq:kl-identity} converts $\delta_*(u)$ to path KL.

For a label bounded by $K_u$, the two squared losses in $D_t$ both lie in $[0,4K_u^2]$. Thus $|\Phi|\le4K_u^2$ almost everywhere under both couplings, and integration against $|\pi^*-\pi|$ gives the linear TV estimate directly. Writing $\pi(da,dy)=P(da)\,r(dy\mid a)$ and disintegrating over the common source marginal gives
\begin{equation}\label{eq:teacher-bound}
\begin{aligned}
2\eps\,\KL(\Dstar\,\|\,\mathbb P^u)&\le\delta_\pi(u)+8K_u^2\,{\rm TV}(\pi,\pi^*),\\
{\rm TV}(\pi,\pi^*)&=\E_{A\sim P}\,{\rm TV}\bigl(r(\cdot\mid A),r^*(\cdot\mid A)\bigr).
\end{aligned}
\end{equation}
Projecting first to $(X_0,X_1)$ and then to $X_1$ gives the remaining inequalities by data processing.
\end{proof}

Here $\pi$ denotes the population law of the teacher pairs. The empirical measure of finitely many saved pairs can have total variation distance one from a continuous target even when the pairs are sampled at equilibrium.

In \eqref{eq:teacher-bound}, $\delta_\pi(u)$ measures the regression error on teacher data, and $\mathrm{TV}(\pi,\pi^*)$ averages the conditional sampling error over the source.
For a teacher that takes $m$ steps of the conditional MALA kernel with $\eta=1$, Lemma~\ref{lemma:iterative-mala-minorization} bounds the conditional TV error by $(1-\delta_{\mathrm M})^m$ at every anchor.
Averaging over $P$ gives $\mathrm{TV}(\pi,\pi^*)\leq(1-\delta_{\mathrm M})^m$. The constant $\delta_{\mathrm M}$ in \eqref{eq:iterative-mala-delta} can be small in high dimension or at low temperature. The assumption that $u$ is bounded can be ensured by clipping the network output at a level $K_u \ge \gamma\|\nabla\ell\|_\infty$, which does not exclude $u^*$.

\subsection{Proofs for Section~\ref{sec:multi}}\label{app:proofs-multi}

\begin{proof}[Proof of Proposition \ref{prop:reduction}]
With $\tau = \gamma(1-t)$ and $\nu = \eps/\gamma$, we have $\eps(1-t) = \nu \tau$ and $F/\eps = \ell/\nu$. Hence $h_t(x) = \E \exp\{ \ell(x + \sqrt{\nu\tau} Z)/\nu\}$, so that $\eps \log h_t(x) = \gamma V(\tau, x; \nu)$, and taking the gradient in $x$ proves \eqref{eq:reduction}. Finally, $G = L^{\rm G}_t/\gamma$ and $D = L^{\rm D}_t/\gamma$, so dividing \eqref{eq:labels} by $\gamma$ gives the conditional means.
\end{proof}

\begin{proof}[Proof of Corollary~\ref{cor:pooled}]
Fix $(\gamma,\eps)$ for which the hypotheses hold and suppress these parameter subscripts. By \eqref{eq:excess} with $\lambda\equiv1$ and the KL identity \eqref{eq:kl-identity},
\[
\frac{\calL_{\beta,1}(u)-\calL_{\beta,1}(u^*)}{2\eps}
 = \KL(\Dstar\|\mathbb P^u)
 \geq \KL(\pi^*\|\pi^u)
 \geq \KL(Q^*\|Q^u).
\]
The first inequality is data processing under $X\mapsto(X_0,X_1)$, whose laws are $\pi^*$ and $\pi^u$. The second follows by projecting the pair onto $X_1$. Multiply throughout by $2\eps\,c(\gamma,\eps)$ and average over $(\gamma,\eps)\sim\rho$. Since both pooled risks are finite, the left-hand side becomes $\calL_\rho(u)-\calL_\rho(u^*)$ by \eqref{eq:student-loss}. For the nonuniform weights discussed after the corollary, the same averaging step applies to the bounds of Remark~\ref{rk:weights} and Appendix~\ref{app:critical} when their weighted right-hand sides are integrable under $\rho$.
\end{proof}

\subsection{Proofs for Section~\ref{sec:iterative-bm}}\label{app:iterative-proof}

\begin{proof}[Proof of Proposition~\ref{prop:iterative-fixed}]
If $\pi_{k-1}=\pi^*$, invariance of each $K_a$ for \eqref{eq:teacher} gives $\widetilde\pi_k=\pi^*$. For every admissible pair $(\beta,\lambda)$, Proposition~\ref{prop:population-bridge-matching} ensures that $L_t^\beta$ has finite $\lambda$-weighted second moment under $\pi^*$ and identifies $u^*$ as in \eqref{eq:population-matching-drift}. Hence Assumption~\ref{assump:exact-population} gives $u_k(t,x)=u^*(t,x)$ for $dt\,\Dstar_t(dx)$-almost every $(t,x)$.
By \eqref{eq:labels}, $u^*$ is also a  displacement regression under $\pi^*$. Lemma~\ref{lem:displacement-projection} therefore applies with $\pi=\pi^*$ and $v=u_k$, giving $\KL(M^{u_k}\|\Dstar)\le D(\pi^*)=0$. Thus $M^{u_k}=\Dstar$ and $\pi_k=(M^{u_k})_{01}=\pi^*$.
\end{proof}

\begin{proof}[Proof of Lemma~\ref{lem:teacher-kl-decrease}]
Let $(A,Z)$ be the pair obtained by applying $K$ to $(A,Y)$. If $(A,Y)\sim\pi^*$, then $(A,Z)\sim\pi^*$ because MALA preserves the conditional target at each source.
The laws of $(A,Y,Z)$ starting from $\pi$ and $\pi^*$ have density ratio $f(A,Y)$, where $f=d\pi/d\pi^*$, since both use the same transition. Conditioning on $(A,Z)$ in the relative entropy chain rule \cite[Thm.~C.3.1]{dupuis1997weak} gives $D(\pi K)\le D(\pi)$, with equality only if $f(A,Y)$ is a function of $(A,Z)$ almost surely under the law starting from $\pi^*$.
At each $a$, the target and Gaussian proposal densities are positive, so the accepted moves starting from the conditional target have positive joint density in $(y,z)$. Thus equality forces $f(a,\cdot)$ to be constant for $P$-almost every $a$. Since both couplings have first marginal $P$, this constant is one. Since $D$ is nonincreasing at each step, equality after $m$ steps requires equality at the first step, hence $\pi=\pi^*$. Conversely, $\pi^*K=\pi^*$ gives equality for every $m$.
\end{proof}

\begin{proof}[Proof of Lemma~\ref{lem:displacement-projection}]
Write $B=B_\pi$ and $R=R^P$. Given both endpoints, $B$ and $\Dstar$ have the same Brownian bridges, so the entropy chain rule gives $\KL(B\|\Dstar)=D(\pi)$. By \eqref{eq:lift}, $\log(d\Dstar/dR)=\log g(X_1)-\log h_0(X_0)$ is bounded. Hence $\KL(B\|R)<\infty$.

We use the Brownian entropy--energy identity. For a law $L$ of finite entropy relative to $R$ with $L_0=P$, its natural-filtration drift $b^L$ satisfies
\[
  \KL(L\|R)=\frac1{2\eps}\E_L\int_0^1\|b^L_t\|^2dt .
\]
Conversely, a weak solution with diffusion coefficient $\sqrt{\eps}I_d$, initial law $P$ and finite expected drift energy has finite entropy relative to $R$. These facts follow by conditioning on $X_0$, scaling by $\sqrt{\eps}$, and applying \cite[Theorem~2 and Proposition~1]{lehec2013entropy}. When the drift of the weak solution is a function of $(t,X_t)$, it is also its natural-filtration drift.

In particular $b^B$ has finite energy, and $X_1-X_0$ has finite second moment under $B$. By the Brownian-bridge drift formula in Remark~\ref{rk:markov} and iterated conditioning, $\E_B[b^B_t\mid X_t]=v(t,X_t)$ for almost every $t$. The mimicking theorem \cite[Corollary~3.7]{brunick2013mimicking} applied to $B$ therefore gives a weak solution with drift $v$, covariance coefficient $\eps I_d$, and the same one-time marginals as $B$. Denote its law by $M$. Since $M_t=(B_\pi)_t$, the drift integral depends only on the $dt\,(B_\pi)_t(dx)$-almost everywhere values of $v$. Conditional Jensen gives
\[
  \E_M\int_0^1\|v(t,X_t)\|^2dt
  =\E_B\int_0^1\|\E_B[b^B_t\mid X_t]\|^2dt
  \le \E_B\int_0^1\|b^B_t\|^2dt .
\]
The entropy--energy identity now gives $\KL(M\|R)\le\KL(B\|R)$. The expectations of $\log g(X_1)-\log h_0(X_0)$ under $M$ and $B$ agree because their initial and terminal marginals agree. Subtracting this common expectation gives $\KL(M\|\Dstar)\le D(\pi)$. Taking the endpoint pair gives the first inequality in \eqref{eq:displacement-projection} by data processing.

For uniqueness, any mixture of two finite-energy solution laws with drift $v$ solves the same martingale problem. Its expected drift energy is the corresponding mixture of the two energies. By the identity above, entropy relative to $R$ is therefore affine on this pair of laws. Strict convexity of relative entropy forces the laws to coincide.
Thus $v\in\mathcal A(P,\eps)$ and $M=M^v$.
Finally, fix $s\in(0,1)$ and join the past and future of $M$ independently given $X_s$, using their conditional laws under $M$. Given the past up to $s$, the conditional future law solves the martingale problem from $(s,X_s)$ for $M$-almost every past. Averaging these laws given $X_s$ preserves the martingale identities. The joined law solves the same martingale problem on each side of $s$ and hence on $[0,1]$, since the coefficients depend only on time and the current state. It has the same one-time marginals and finite energy, so uniqueness identifies it with $M$. This conditional independence at every deterministic $s$ gives the Markov property.
\end{proof}

To prove part (ii) of Theorem~\ref{thm:iterative-db}, we first verify the explicit teacher contraction for $0<\eta<2$. The argument keeps the anchor fixed and is uniform in its value.

\begin{lemma}[KL contraction for MALA]\label{lemma:iterative-mala-minorization}
Under Assumption~\ref{assump:loss}, let $K_a$ be the MALA kernel \eqref{eq:mala} with $0<\eta<2$ and target law $r_a(dz)=r^*(z\mid a)\,dz$. For every anchor $a$, probability law $\mu$ and integer $m\ge1$,
\begin{equation}\label{eq:iterative-conditional-contraction}
 \KL(\mu K_a^m\|r_a)
 \le \big(1-\eta(2-\eta)^{1+d/2}\delta_{\mathrm M}\big)^m\KL(\mu\|r_a),
\end{equation}
where
\begin{equation}\label{eq:iterative-mala-delta}
 \delta_{\mathrm M}=2^{-d/2}\exp\!\left\{-\frac{\sup F-\inf F}{\eps}
                          -\frac{\|\nabla F\|_\infty^2}{2\eps}\right\}.
\end{equation}
At $\eta=1$, the kernel satisfies the Doeblin minorization $K_a(y,dz)\ge\delta_{\mathrm M}\,r_a(dz)$ for every $a,y$. 
Consequently, for every anchor $a$, probability law $\mu$ and integer $m\ge1$, we also have
\[
 \mathrm{TV}(\mu K_a^m,r_a)\le (1-\delta_{\mathrm M})^m.
\]
\end{lemma}

\begin{proof}[Proof of Lemma~\ref{lemma:iterative-mala-minorization}]
Fix $a$ and set $s=1-\eta$. By \eqref{eq:coupling}, $r_a=hG_a$ with $G_a=\mathcal N(a,\eps I_d)$ and $h$ proportional to $e^{F/\eps}$. The Gaussian kernel $Q_a(y,\cdot)=\mathcal N(a+s(y-a),\eps(1-s^2)I_d)$ is reversible for $G_a$. Relative to $Q_a$, the MALA proposal shifts the mean by $\eta\nabla F(y)$ and adds $\eps\eta^2 I_d$ to the covariance. Completing the square in their densities gives
\[
 p_a(y,z)\ge c\,q_a(y,z),\qquad c=(1-\eta/2)^{d/2}\exp\big(-\|\nabla F\|_\infty^2/(2\eps)\big).
\]
Multiplying by $r_a(dy)$ gives a lower bound on the forward proposal measure. Reversibility of $Q_a$ gives the same bound in reverse. Taking the minimum and adding the rejection measure yields
\[
 r_a(dy)K_a(y,dz)\ge c(\inf h)\,G_a(dy)Q_a(y,dz).
\]

For $f=d\mu/dr_a$ of finite entropy, write $\operatorname{Ent}_\nu(f)=\inf_{b>0}\int\big(f\log(f/b)-f+b\big)\,d\nu$. The integrand is nonnegative. Averaging the conditional entropies under the preceding measure bound gives
\[
\begin{aligned}
\operatorname{Ent}_{r_a}(f)-\operatorname{Ent}_{r_a}(K_af)
 &=\int \operatorname{Ent}_{K_a(y,\cdot)}(f)\,r_a(dy)\\
 &\ge c(\inf h)\big(\operatorname{Ent}_{G_a}(f)-\operatorname{Ent}_{G_a}(Q_af)\big).
\end{aligned}
\]
Gaussian entropy contraction \cite[Eq.~(2.23)]{ledoux2015stein} gives $\operatorname{Ent}_{G_a}(Q_af)\le s^2\operatorname{Ent}_{G_a}(f)$ for $0<s<1$. For $s<0$ the same estimate follows by reflection about $a$, and for $s=0$, $Q_af$ is constant. The variational formula gives $\operatorname{Ent}_{r_a}(f)\le(\sup h)\operatorname{Ent}_{G_a}(f)$. Since $K_a$ is reversible, $\operatorname{Ent}_{r_a}(K_af)=\KL(\mu K_a\|r_a)$. Thus one step decreases KL by at least the fraction
\[
 c(1-s^2)\frac{\inf h}{\sup h}
 = c\,\eta(2-\eta)e^{-(\sup F-\inf F)/\eps}
 = \eta(2-\eta)^{1+d/2}\delta_{\mathrm M}.
\]
Iterating proves \eqref{eq:iterative-conditional-contraction}.

At $\eta=1$, $Q_a(y,\cdot)=G_a$ for every $y$. Since $\sup h\le e^{(\sup F-\inf F)/\eps}$, the same proposal bound gives $p_a(y,z)\,dz\ge(c/\sup h)\,r_a(dz)\ge\delta_{\mathrm M}\,r_a(dz)$. Applying it in both directions in the Metropolis acceptance rule yields $K_a(y,dz)\ge\delta_{\mathrm M}\,r_a(dz)$.
Write $\Pi_a(y,\cdot)=r_a$ and $L_a=(K_a-\delta_{\mathrm M}\Pi_a)/(1-\delta_{\mathrm M})$. The residual kernel $L_a$ preserves $r_a$, so $L_a\Pi_a=\Pi_a L_a=\Pi_a$ and
\[
 K_a^m=\big(1-(1-\delta_{\mathrm M})^m\big)\Pi_a+(1-\delta_{\mathrm M})^m L_a^m .
\]
It follows that $\mathrm{TV}(\mu K_a^m,r_a)=(1-\delta_{\mathrm M})^m\mathrm{TV}(\mu L_a^m,r_a)\le (1-\delta_{\mathrm M})^m$.
\end{proof}

\begin{proof}[Proof of Theorem~\ref{thm:iterative-db}]
\noindent{Proof of (i):} To prove weak convergence, we express the KL decrease in one MALA step as a relative entropy. Write $K$ for one conditional MALA step on pairs, leaving $a$ fixed. For a coupling $\pi$ with first marginal $P$ and $D(\pi)<\infty$, compare the following laws on $(a,y,z)$:
\[
 J_\pi=\pi(da,dy)K_a(y,dz),\qquad
 H_\pi=(\pi K)(da,dz)K_a(z,dy).
\]
By detailed balance, $J_{\pi^*}=H_{\pi^*}$.
Applying the relative entropy chain rule \cite[Thm.~C.3.1]{dupuis1997weak} to $J_\pi$ and $J_{\pi^*}$, first conditioning on $(a,y)$ and then on $(a,z)$, gives
\[
 d(\pi):=\KL(J_\pi\|H_\pi)=D(\pi)-D(\pi K).
\]
By Lemma~\ref{lem:teacher-kl-decrease} with one MALA step, $d(\pi)=0$ if and only if $\pi=\pi^*$.

Since $m_k\ge1$, the teacher step gives $D(\widetilde\pi_k)\le D(\pi_{k-1})-d(\pi_{k-1})$. By Assumption~\ref{assump:exact-population} with $\beta\equiv1$, $u_k$ is the displacement regression under $\widetilde\pi_k$. Whenever $D(\pi_{k-1})<\infty$, the teacher bound gives $D(\widetilde\pi_k)<\infty$, so Lemma~\ref{lem:displacement-projection} applies with $v=u_k$. It gives $u_k\in\mathcal A(P,\eps)$ and $D(\pi_k)=D((M^{u_k})_{01})\le D(\widetilde\pi_k)$. Starting from $D(\pi_0)<\infty$, both updates are thus defined in every round, with strict descent whenever $\pi_{k-1}\ne\pi^*$. A fixed point must have coupling $\pi^*$, at which \eqref{eq:labels} identifies the drift. Proposition~\ref{prop:iterative-fixed} gives existence.

Finally, $\sum_{k=1}^\infty d(\pi_{k-1})\le D(\pi_0)$ by descent. Relative entropy sublevels with respect to the fixed probability $\pi^*$ are weakly compact. The maps $\pi\mapsto J_\pi,H_\pi$ are weakly continuous: given $(a,y)$, the Gaussian proposal in \eqref{eq:mala} is continuous in $(a,y)$ for each noise draw, and the acceptance probability is continuous as well. Integrating any bounded continuous test function over the accepted and rejected moves thus gives a bounded continuous function of $(a,y)$ by dominated convergence. The same argument applies to the reverse transition defining $H_\pi$ after forming $\pi K$. Joint lower semicontinuity of relative entropy now gives $d(\bar\pi)=0$ for every weak limit point $\bar\pi$ of the iterates. Each such limit still has first marginal $P$ and satisfies $D(\bar\pi)<\infty$, hence equals $\pi^*$. Compactness gives convergence of the full sequence, and projection onto the endpoint gives the marginal conclusion.

\smallskip
\noindent{Proof of (ii):} The projection inequality from part (i) and \eqref{eq:iterative-teacher-contraction} give
$D(\pi_k)\le D(\widetilde\pi_k)\le\rho_{\mathrm M} D(\pi_{k-1})$.
Induction gives the coupling bound in \eqref{eq:iterative-db-kl-rate}; projecting to the second coordinate gives its marginal bound.

For $0<\eta<2$, apply Lemma~\ref{lemma:iterative-mala-minorization} at each anchor with $\mu=\pi_{k-1}(\cdot\mid a)$ and $m=m_k$. Integrating over $a\sim P$ gives $D(\widetilde\pi_k)\le (1-\eta(2-\eta)^{1+d/2}\delta_{\mathrm M})^{m_k}D(\pi_{k-1})$ by the entropy chain rule. The student inequality from part (i) and induction then give the stated exponent $N_k$.
\end{proof}

\section{Experimental details and additional results}\label{app:implementation}

\subsection{Shared implementation}\label{app:exp-shared}

\paragraph{Teacher}

For $N$ anchors, $H$ reward parameters, $K$ copies and $R$ temperature legs, the teacher holds $NHKR$ endpoints, together with the cached values of $\ell$ and $\nabla \ell$ at the endpoints. Anchor $i$ has the logarithmic ladder
\[
\eps_{ij} = \eps_{\min} (\eps_{\max}/\eps_{\min})^{(j-1+U_i)/R}, \qquad U_i \sim {\rm Unif}[0,1), \quad j = 1,\ldots,R,
\]
shared across reward parameters and copies. At teacher equilibrium, averaging the loss of a fixed drift over the shifts $U_i$ gives \eqref{eq:student-loss} with equal mass on each anchor and each $\gamma_h$ and a log-uniform distribution for $\eps$ on $[\eps_{\min},\eps_{\max}]$. The log Metropolis--Hastings ratio for the proposal \eqref{eq:mala} is
\[
r_{\rm MH} = \frac{U_{a,\gamma}(y') - U_{a,\gamma}(y)}{\eps} + \frac{\|y' - y - \eta\nabla U_{a,\gamma}(y)\|^2 - \|y - y' - \eta \nabla U_{a,\gamma}(y')\|^2}{4\eta\eps}.
\]
The acceptance probability is $\min\{1,\exp(r_{\rm MH})\}$. After initialization, each MALA proposal requires one new evaluation of $(\ell,\nabla\ell)$ at the proposed endpoint. On acceptance we replace both the endpoint and its cached values. On rejection we retain both. Swaps carry the caches with the endpoints, and a warm start at the next $\gamma$ reuses them because $\ell$ and $\nabla\ell$ are independent of $\gamma$ and $\eps$. After every two MALA steps, one adjacent swap \eqref{eq:swap} is proposed, cycling through the pairs $(1,2), (2,3), \ldots, (R-1,R)$; the cycle position is kept per group across batches and epochs.

The endpoints for the smallest $\gamma$ are initialized at $a + 0.1\gamma_{\min} \nabla\ell(a) + 0.5\sqrt{\eps}\,Z$. In the warm-up, each reward parameter in increasing order receives $L_1$ MALA steps, starting from the endpoints of the previous one, and then all reward parameters receive $L_1'$ further steps. Each entry in the training schedules below lasts seven epochs, and the final value continues to the end. The MALA totals count the proposals per chain, including both warm-up blocks.

\paragraph{Student}

The student $b_\theta(\tau,x,\nu)$ is a multilayer perceptron with SiLU activations. Its inputs are $(s,x,\log\nu)$ with $s=\tau/\gamma_{\max}$, where $\gamma_{\max}$ is the largest training reward. All three main experiments use Adam without weight averaging. In each synthetic example, we keep the source anchors fixed across five independent training repetitions. For each repetition we generate a new teacher trajectory and draw a new network initialization, both shared by the six students. The reported training times are for one run with the HY label and $\lambda=1$. They cover the joint teacher--student stage after warm-up and exclude evaluation and plotting.

\paragraph{Training batches}
Batch size counts endpoints. With $R$ temperature legs per group and a batch capacity of $m$ endpoints, a full batch contains $\lfloor m/R\rfloor$ groups. The final batch of an epoch can contain fewer groups. Checkpoints store the teacher endpoints and caches, the group order and position, the swap counters, the network and optimizer states, and the random number generator states.

\paragraph{Weighted bridge residual}
Let $p(t)$ be the density used to sample the bridge time. For the reduced label $L_t^\beta/\gamma$, each sampled residual in \eqref{eq:student-loss} has squared-loss weight
\[
w=c(\gamma,\eps)\gamma^2\,\frac{\lambda(t)}{p(t)}.
\]
In the paired experiments of Section~\ref{subsec:labels-exp}, all students use the same batch order, the same underlying uniform draws $U\sim{\rm Unif}(0,1)$ for the bridge times, and the same Gaussian bridge noise $Z$. With $c=1/\gamma$, for $\lambda(t)=1$ and $\lambda(t)=1-t$ we set $t=U$, giving $w=\gamma$ and $w=\gamma(1-t)$, respectively. For $\lambda(t)=1/(2\sqrt{1-t})$ we set $t=1-(1-U)^2$, giving $p=\lambda$ and $w=\gamma$. Since the training loss depends on the weight and label, Section~\ref{subsec:labels-exp} compares the fits using common endpoint and drift errors.

We obtain the gradient label from $\nabla F(Y)=\gamma\nabla\ell(Y)$ using the teacher's cached gradient. For labels involving displacement, we compute the numerator from the bridge noise as
\[
\Delta_t=Y-B_t=(1-t)(Y-A)-\sqrt{\eps t(1-t)}\,Z.
\]
For DB, the target in the weighted residual $\sqrt w\,(b_\theta-L_t^{\rm D}/\gamma)$ is evaluated as
\[
\sqrt w\,L_t^{\rm D}/\gamma
=\frac{\sqrt{\gamma(1-t)}}{\gamma}(Y-A)-\sqrt{(\eps/\gamma)t}\,Z .
\]
This form avoids division by $1-t$ near the terminal time. For HY, substitution of its coefficient in \eqref{eq:hybrid} gives the reduced target $L_t^{\rm H}/\gamma=(\nabla\ell(Y)+\Delta_t)/(1+\gamma(1-t))$, which is finite at the terminal time.
Across the parameter grid in both synthetic examples, the HY coefficient on the gradient label is at least $1/2$. At $\gamma=1/8$, the coefficient on the displacement label is at most $1/9$.

\subsection{Evaluation protocol}\label{app:evaluation}

\paragraph{Sliced Wasserstein distance}
Let $Y$ and $Y'$ denote the generated and reference endpoint samples, respectively. For unit directions $v_1, \ldots, v_M$ and quantile levels $p_j = (j - 1/2)/J$, we use
\[
\widehat{\SW}(q_\theta, Q^*_{\rm ref}) = \Big[ \frac{1}{MJ} \sum_{m=1}^M \sum_{j=1}^J \big( \hat F^{-1}_{v_m^\top Y}(p_j) - \hat F^{-1}_{v_m^\top Y'}(p_j) \big)^2 \Big]^{1/2},
\]
where each $\hat F^{-1}$ is the linearly interpolated empirical quantile function of the corresponding projected samples, with $J=512$. The same $M$ directions are used for all evaluations of a given example. We use the original coordinates. In each repeat the 512 generated endpoints and 512 reference endpoints use the same 512 anchors. We use the same five sets of evaluation anchors, reference endpoints and Brownian increments for all fitted models. At each parameter pair, Tables~\ref{tab:2d} and~\ref{tab:16d} summarize the 25 distances from the five fits and five evaluations by their mean and sample standard deviation. For the reference-to-reference comparison we draw a second conditional reference endpoint at each of the same anchors.

\paragraph{Late-time drift error}
At each point of the evaluation grid, we take the first 64 anchor--reference endpoint pairs of each evaluation and form $B_t$ by \eqref{eq:bridge} at $t=0.99$ with independent Gaussian noise. For each student we average $\|u_\theta(t,B_t)-u^*_{\rm ref}(t,B_t)\|^2$ over these same states, where $u^*_{\rm ref}(t,x)=\E[\gamma\nabla\ell(Y)\mid B_t=x]$ is evaluated under the numerical reference to the optimal bridge. Appendices~\ref{app:exp-2d} and~\ref{app:exp-16d} describe how we compute the endpoint and drift references in each example.

The drift MSE measures local accuracy near the terminal time, while the terminal $\SW$ measures the error in the distribution generated over the full trajectory. For each fitted student in Table~\ref{tab:labels}, we first average each error with equal weight over the 16 parameter pairs within each evaluation. Each configuration row reports the mean and sample standard deviation over the resulting 25 grid averages.

\subsection{Two-dimensional example}\label{app:exp-2d}

\paragraph{Source and loss}

The reference $P$ is $\calN\big((-1,0)^\top, \Sigma\big)$ with $\Sigma = \begin{bmatrix} 0.2 & 0.04 \\ 0.04 & 0.25 \end{bmatrix}$, represented by $N = 2{,}000$ anchors, and the loss is
\[
\ell(y) = 2y_1 - 0.075 y_1^2 - 1.5\big[y_2 - 1.35 \sin(1.25 y_1)\big]^2,
\]
which rewards moving to the right along a curved ridge.

\paragraph{Training}

We train at $\gamma\in\{1/8,1/4,1/2,1\}$ with temperatures in $[1/64,1/2]$, four copies per anchor and four temperature legs per copy. With MALA step size $0.025$, each warm-up block takes 512 steps. The successive numbers of MALA steps per training visit are $64,32,16,8,4,2$, giving 2,122 steps per chain over warm-up and 150 training epochs. The student has hidden widths $(64,64)$ and uses a batch size of 512 and a learning rate of $10^{-3}$. The joint stage comprised 37,500 Adam updates and took 143 seconds on one CPU thread.

\paragraph{Evaluation and additional results}

\begin{figure}[t]
\centering
\includegraphics[width=\linewidth]{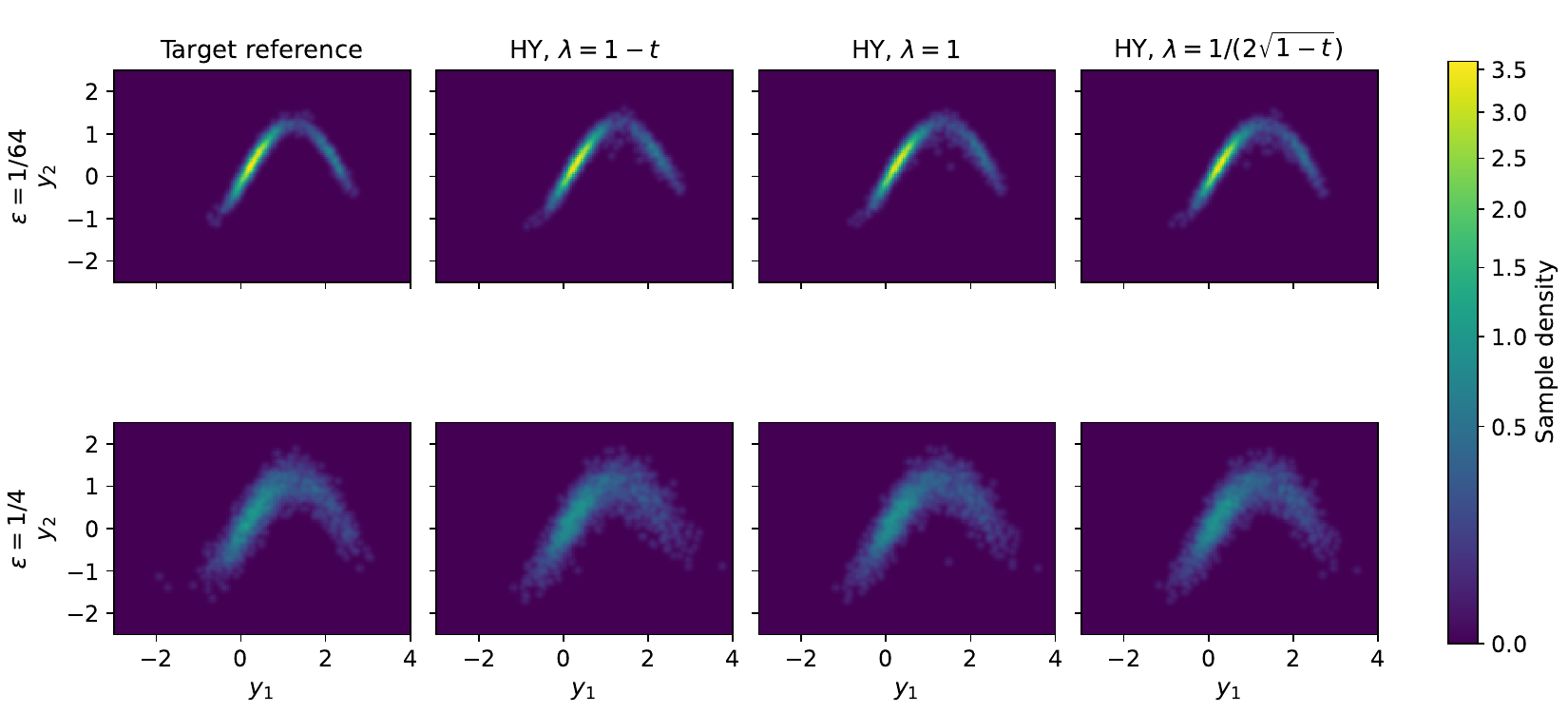}
\caption{Two-dimensional example. Sample densities for the reference and the three HY time weights at $\gamma=1$. Each panel uses 2,560 endpoints with common bins, smoothing and color scale.}
\label{fig:2d-hy-weights}
\end{figure}

We evaluate at all four training reward strengths and at $\eps\in\{1/64,1/16,1/4,1/2\}$. We use $M=64$ directions for $\SW$. For each anchor, the conditional law \eqref{eq:teacher} is integrated analytically in $y_2$ and the resulting density of $y_1$ is normalized on $[-8,8]$ with grid spacing $0.005$. To evaluate $u^*_{\rm ref}$ at $t=0.99$, we integrate analytically in the second coordinate and use trapezoidal quadrature with spacing $0.0025$ in the first. Figure~\ref{fig:2d-hy-weights} compares the generated densities for the three HY time weights in Section~\ref{subsec:labels-exp}.

\subsection{Sixteen-dimensional example}\label{app:exp-16d}

\paragraph{Source and loss}

\begin{figure}[t]
\centering
\includegraphics[width=\linewidth]{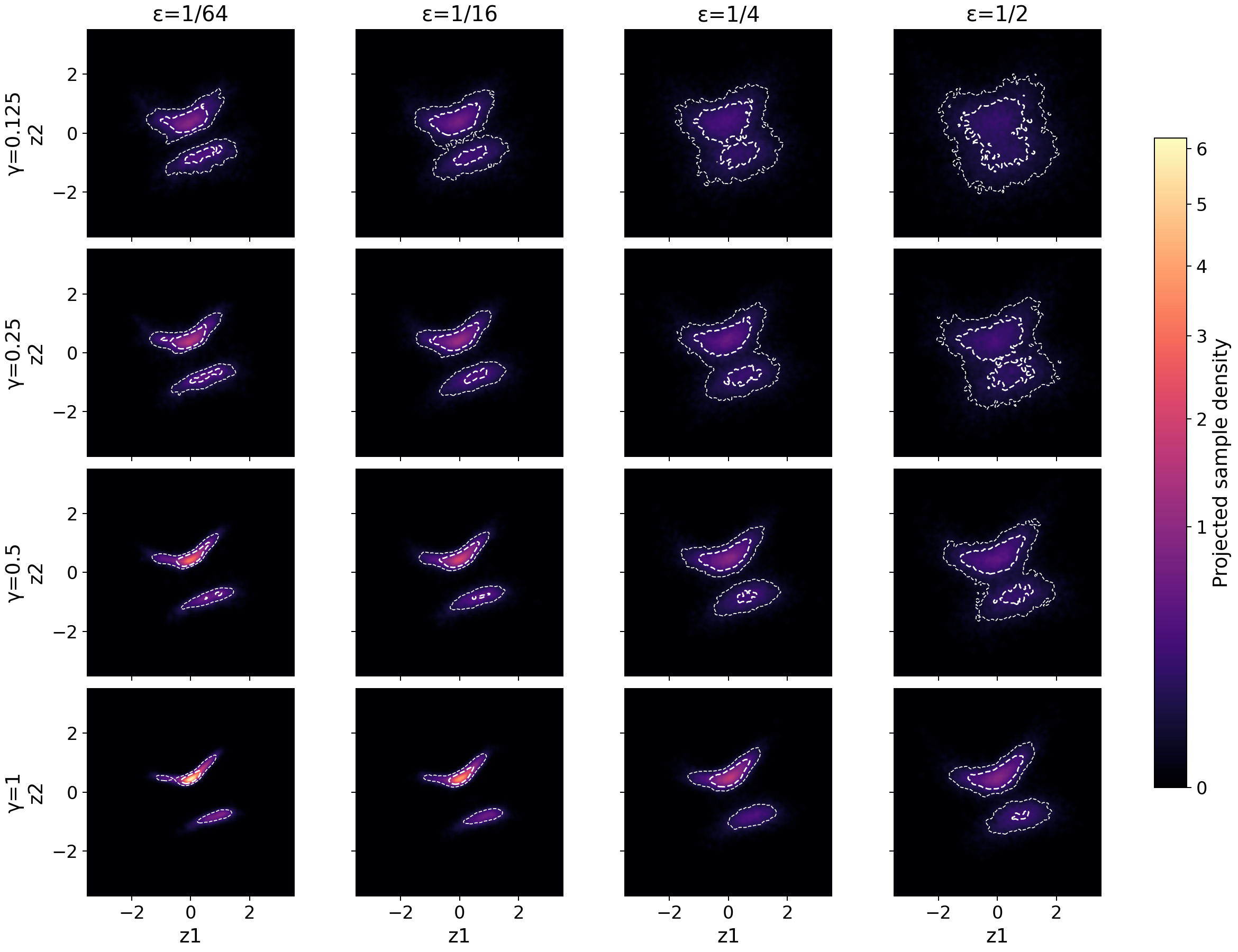}
\caption{Sixteen-dimensional example, shown in the first two coordinates of $z=Hy$ defined in Appendix~\ref{app:exp-16d}. Densities of the generated samples (KDE as in Figure \ref{fig:2d}), with the 50\% and 90\% highest-density contours of a KDE fitted to the 20,000 projected reference samples per parameter pair (dashed). The student uses the hybrid label with $\lambda(t)=1$.}
\label{fig:16d}
\end{figure}

The reference $P$ is $\calN(0, 0.5 I_{16})$ with $N = 2{,}000$ anchors. The loss is the log density of an eight-component Gaussian mixture in coordinates $z=Hy$, where $H$ is the Sylvester Hadamard matrix divided by four. Figure~\ref{fig:16d} uses the first two coordinates of $z$. The component weights, in order, are $(.08,.20,.25,.12,.04,.10,.13,.08)$. Write $z=(v,w)\in\R^2\times\R^{14}$. The component means in $v$ are $(x,f(x))$. The first four use $x=-1.8,-.6,.6,1.8$ and $f(x)=.42(x+.35)^2+.55+.15x$. The last four use $x=-.4,.4,1.2,2$ and $f(x)=-.18(x-.8)^2-1.05+.28x$. Their variances along the unit tangent and normal to the curve are $(.65,.07)$ and $(.32,.14)$, respectively.

Index components by $j=0,\ldots,7$. Given $v$ in component $j$, the coordinates $w_l$ are independent Gaussians, $l=1,\ldots,14$. Their means are $.15\cos((j+1)l)+.12(\cos l,\sin l)\cdot(v-\E_j v)$ and their variances are $d_{(l+1-j)\bmod 4}$ for $(d_0,d_1,d_2,d_3)=(.55,.8,1.1,1.45)$.

\paragraph{Training}

We train at $\gamma\in\{1/8,1/4,1/2,1\}$ with temperatures in $[1/64,1]$, four copies per anchor and four temperature legs per copy. With MALA step size $0.025$, each warm-up block takes 1,024 steps. The successive numbers of MALA steps per training visit are $128,64,32,16,8,4,2$, giving 4,128 steps per chain over warm-up and 200 training epochs. The student has hidden widths $(128,128)$ and uses a batch size of 512 and a learning rate of $10^{-3}$. The joint stage comprised 50,000 Adam updates and took 1,764 seconds on one CPU thread.

\paragraph{Evaluation references}

We evaluate at all four training reward strengths and at $\eps\in\{1/64,1/16,1/4,1/2\}$. We use $M=128$ directions for $\SW$. For each parameter pair, we first construct a pool of 20,000 anchor--reference endpoint pairs. We draw row indices uniformly with replacement for the five evaluations and use the same indices throughout the evaluation grid.

Since $\ell$ is the logarithm of a Gaussian mixture, the conditional density \eqref{eq:teacher} is a Gaussian times the $p$-th power of the mixture, $p = \gamma/\eps$. For $p<1$ we sample by exact rejection. For $p\in\{1,2,4,8\}$ we expand the power into a mixture of Gaussian products and sample exactly. At the four parameter pairs with $p \in \{16,32,64\}$, we use sampling importance resampling: for each anchor, 2{,}048 candidates are drawn from a defensive proposal, a mixture of local Gaussian approximations with heavy-tailed Student-$t$ components, initialized by a mode search from each of the eight Gaussian components, and the reference samples at that anchor are resampled from these candidates according to the normalized importance weights. Table \ref{tab:ess} reports the effective sample size $1/\sum_k w_k^2$ of the normalized weights over the 2{,}000 anchors. The effective sample size measures only the degeneracy of the weights among the candidates: the medians are high, although individual anchors have ESS as low as 2.7. Even a high ESS can miss bias if the proposal fails to cover a region of target mass. For the reference-to-reference comparison at these four pairs, we use fresh candidate pools for the second reference sample. At these four parameter pairs, the reported standard deviations reflect training and evaluation variability conditional on the fixed importance-resampled reference pool for each pair.

\begin{table}[t]
\centering\small
\begin{tabular}{cccccc}
\toprule
$(\gamma,\eps)$ & $p=\gamma/\eps$ & median ESS & 1\% quantile & minimum & max.\ weight \\
\midrule
$(1/4, 1/64)$ & 16 & 1{,}991 & 1{,}128 & 110 & 0.09 \\
$(1/2, 1/64)$ & 32 & 1{,}978 & 660 & 4.4 & 0.47 \\
$(1, 1/64)$ & 64 & 1{,}961 & 329 & 2.7 & 0.61 \\
$(1, 1/16)$ & 16 & 1{,}785 & 69 & 4.9 & 0.45 \\
\bottomrule
\end{tabular}
\caption{Effective sample sizes of the importance-resampled 16D references, over the 2{,}000 anchors, with 2{,}048 candidates per anchor.}
\label{tab:ess}
\end{table}

To evaluate $u^*_{\rm ref}$ at $t=0.99$, we compute the Gaussian-product posterior mean when $\gamma/\eps$ is a positive integer at most eight. For the remaining parameter pairs we use a shifted Gaussian proposal and average two independently scrambled Sobol estimates with 2,048 nodes each.

\paragraph{Projected densities}

Figure~\ref{fig:16d} shows the two-dimensional projection used to visualize the sixteen-dimensional endpoint distributions in Section~\ref{subsec:16d}.

\subsection{Latent image example}\label{app:exp-fashion}

\paragraph{Source and loss}

We encode Fashion-MNIST trousers with a pretrained VAE. To standardize the codes, we subtract a frozen 64-dimensional mean and divide by a scalar scale factor (approximately $0.438271$), both computed on the sneaker and ankle-boot training subset. The training anchors are the first 1,024 codes in the fixed pool of 2,000 training trousers. To evaluate the loss at a code $y$, we undo the standardization. The decoder maps the unstandardized code to a $64\times64$ image. Average pooling with a $4\times4$ kernel gives 256 inputs for the frozen classifier, which has one hidden layer of width 64 with a SiLU activation. Writing $f(y)$ for its non-dress logit divided by the calibration temperature, we use the logistic loss $\ell(y)=\log(1+e^{-f(y)})$. The teacher differentiates this loss with respect to the standardized latent code. The student uses the gradients cached by the teacher, and latent sample generation uses only the learned drift, so neither step requires further classifier evaluations.

\paragraph{Training}

We train at $\gamma\in\{10,15,20\}$ with temperatures in $[0.1,0.225]$, one copy per anchor and two temperature legs. With MALA step size $0.05$, each warm-up block takes 256 steps. The successive numbers of MALA steps per training visit are $32,16,8,4,2$, giving 1,276 steps per chain over warm-up and 200 training epochs. The student has hidden widths $(256,256,256)$ and appends $\sin(2\pi f s)$ and $\cos(2\pi f s)$ for $f=1,2,4,8,16,32$ to its inputs. It uses a batch size of 128 and a learning rate of $3\times10^{-4}$. The joint stage comprised 9,600 Adam updates and took 2,923 seconds on two CPU threads.

\paragraph{Evaluation and additional images}

\begin{figure}[t]
\centering
\includegraphics[width=\linewidth]{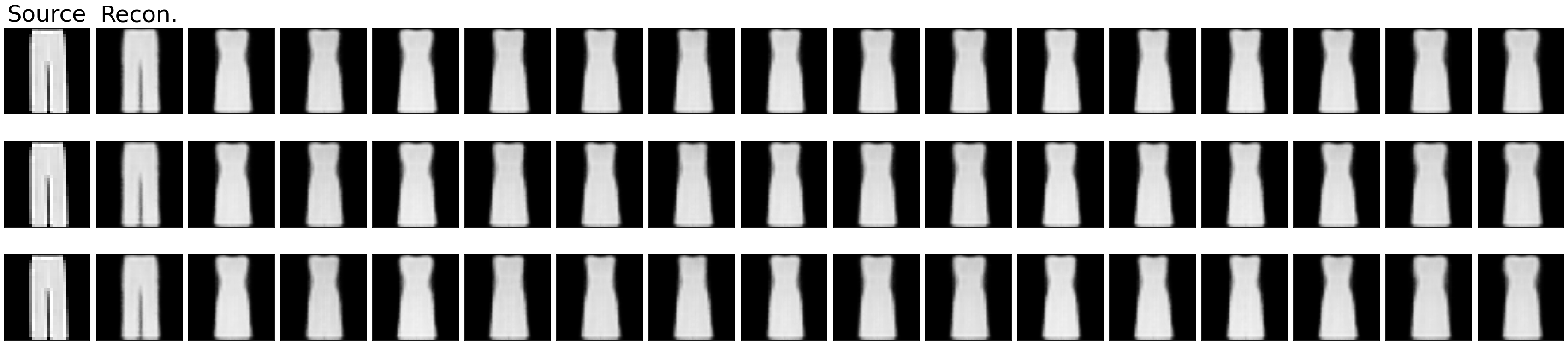}
\caption{Latent image example. Fifteen worst-case samples per $\eps$ ($0.1$, $0.15$, and $0.225$ from top to bottom) from the source in Figure \ref{fig:fashion-gamma}, with $\gamma = 15$, without selection. The Brownian increments are shared across $\eps$.}
\label{fig:fashion-draws}
\end{figure}

\begin{figure}[t]
\centering
\includegraphics[width=\linewidth]{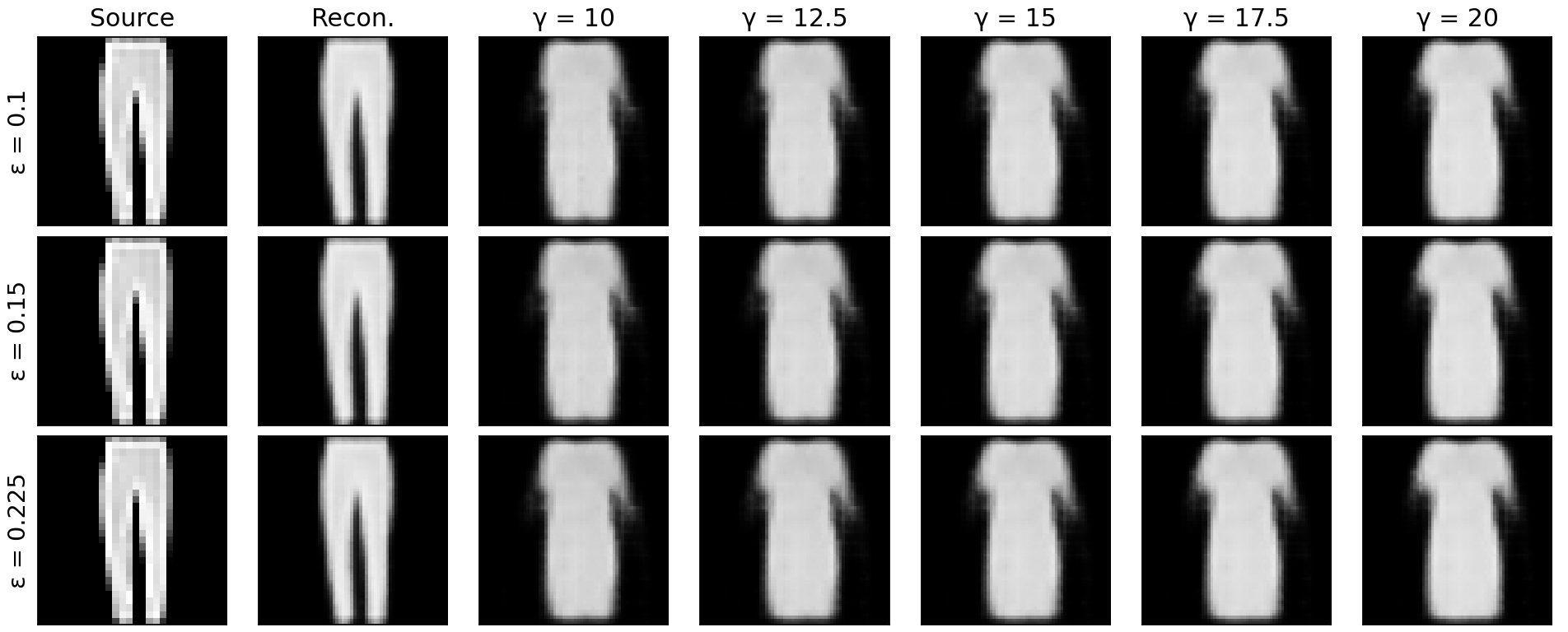}
\caption{Latent image example. Decoded samples from a second held-out trouser source. The generated silhouettes have short sleeves across the displayed reward strengths and temperatures.}
\label{fig:fashion-second-source}
\end{figure}

For each source and draw, we use the same Brownian increments across the parameter grid. For Figure~\ref{fig:cloud}, we use five groups of 128 held-out trousers, with distinct sources within each group. At each parameter pair, we generate one endpoint per source in each group, giving 640 endpoints from 484 distinct sources overall. The reported means and variances use all 640 endpoints. The principal-component axes are the same throughout. The decoded image grid in Figure~\ref{fig:fashion-gamma} includes the held-out reward strengths $12.5$ and $17.5$. Figure~\ref{fig:fashion-draws} shows all fifteen draws from its source at fixed $\gamma=15$, and Figure~\ref{fig:fashion-second-source} shows decoded samples from a second source.

\section{Effect of temperature exchange on teacher mixing}\label{app:teacher-exchange}

We compare conditional MALA with and without temperature swaps in a symmetric double well.

We fix one source point $a=(0.1,0)$ in coordinates $(s,v)$ rotated by $32^\circ$ and take $\gamma=1$. The loss is $\ell(s,v)=L^2 h(s/L)-0.1s+0.004$, with $L=1.5$ and $h(0)=h'(0)=0$. Its even curvature $h''(z)$ equals $1.25$ for $|z|\leq0.07$, tapers as $0.625[1+\cos(\pi(|z|-0.07)/0.02)]$ up to $|z|=0.09$, and vanishes thereafter. The linear terms in $s$ cancel in \eqref{eq:teacher}, giving $r_\eps(s,v\mid a)\propto\exp\{[L^2h(s/L)-(s^2+v^2)/2]/\eps\}$. The modes are at $(\pm0.15,0)$, with mass $1/2$ on either side of $s=0$ by symmetry. The barrier is $44.47$ times the coldest temperature and $0.69$ times the hottest.

We run 512 independent replica groups for 1,024 MALA steps ($\eta=0.5$) at each of seven temperatures $\eps_j=5\times10^{-5}\,2^{j-1}$, $j=1,\ldots,7$. In each of five paired runs, the two arms share initial states, proposal noise and local acceptance uniforms. One arm also attempts an adjacent swap every two steps as in Section \ref{subsec:teacher}. Every cold endpoint starts in the right well under the standard initializer.

\begin{figure}[t]
\centering
\includegraphics[width=.78\linewidth]{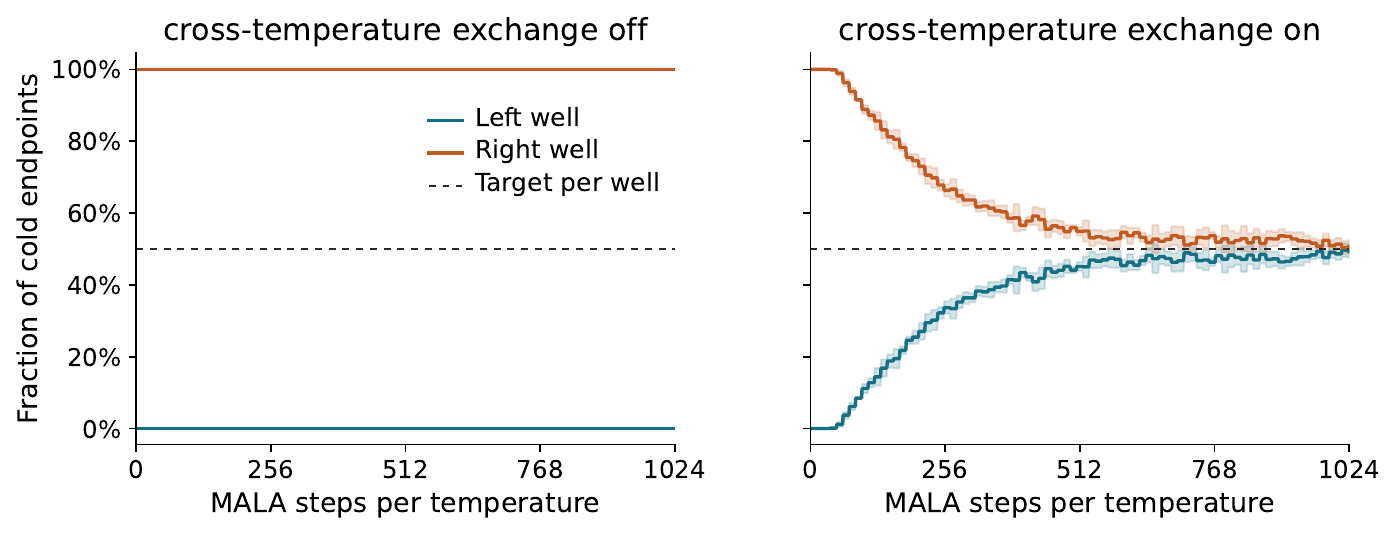}
\caption{Symmetric double well. Fraction of the 512 cold endpoints in each well. Swaps are disabled in the left panel and enabled in the right. Lines and bands give the mean and one sample standard deviation across five runs. The dashed line marks the exact target mass.}
\label{fig:teacher-exchange}
\medskip

\includegraphics[width=.98\linewidth]{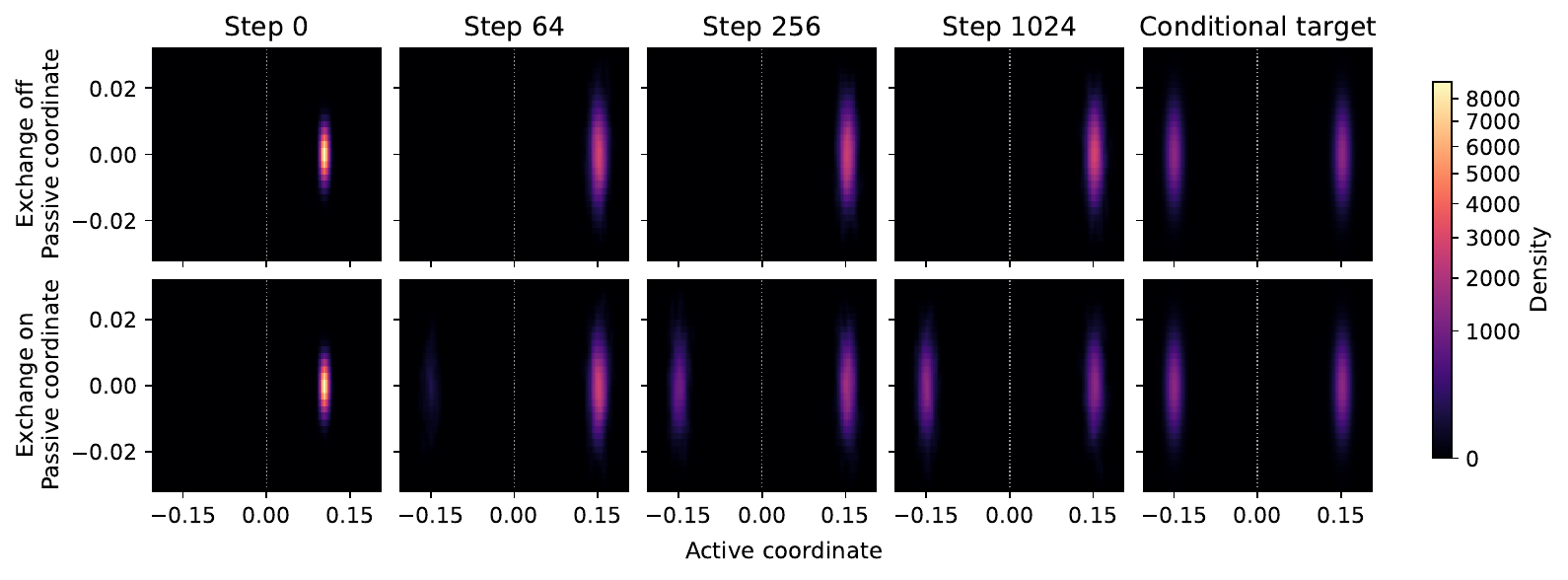}
\caption{Symmetric double well. Cold endpoint densities with swaps disabled (top) and enabled (bottom). Each sample panel pools 2,560 endpoints from five runs. The target uses quadrature in $s$ and the Gaussian law in $v$. All panels share axes, bins, one-bin Gaussian smoothing and a color scale.}
\label{fig:teacher-exchange-density}
\end{figure}

With swaps disabled, all cold endpoints stay on the right (Figure \ref{fig:teacher-exchange}). With swaps enabled, the left-well fraction reaches $33.67\%$ at step 256, $45.12\%$ at step 512 and $(49.30\pm1.71)\%$ at step 1,024. Every cold slot visits the left well and returns to the right at least once, with all cold-slot crossings due to accepted swaps. Figure \ref{fig:teacher-exchange-density} shows the accumulation of mass around the left mode.

\end{document}